\documentclass{article}

\usepackage{microtype}
\usepackage{graphicx}
\usepackage{subcaption}
\usepackage{booktabs} 

\usepackage{hyperref}

\usepackage[preprint]{icml2027}

\usepackage{amsmath}
\usepackage{amssymb}
\usepackage{mathtools}
\usepackage{amsthm}

\usepackage[T1]{fontenc}

\usepackage[capitalize,noabbrev]{cleveref}

\theoremstyle{plain}

\theoremstyle{definition}

\theoremstyle{remark}

\usepackage[textsize=tiny]{todonotes}

\usepackage{xspace}
\usepackage{placeins}
\newcommand{\qwen}{Qwen3-30B\xspace}
\newcommand{\qwenfourb}{Qwen3-4B\xspace}
\newcommand{\nmc}{NMC-Base\xspace}
\newcommand{\tomhr}[1]{}
\newcommand{\flosr}[1]{}
\icmltitlerunning{Recovery, Transfer and Forgetting with On-Policy Distillation}

\begin{document}

\twocolumn[
  \icmltitle{
  Recovery, Transfer and Forgetting with On-Policy Distillation
  }



  \icmlsetsymbol{equal}{*}

  \begin{icmlauthorlist}
    \icmlauthor{Ashutosh Adhikari}{uoe}
    \icmlauthor{Florian Strub}{cohere}
    \icmlauthor{Tom Hosking}{cohere}
  \end{icmlauthorlist}

  \icmlaffiliation{cohere}{Cohere}
  \icmlaffiliation{uoe}{University of Edinburgh}

  \icmlcorrespondingauthor{Ashutosh Adhikari}{ashutosh.adhikari@ed.ac.uk}
  \icmlcorrespondingauthor{Tom Hosking}{tomhosking@cohere.com}

  \icmlkeywords{On-Policy Distillation, Transfer Learning, Machine Learning, ICML}

  \vskip 0.3in
]



\printAffiliationsAndNotice{}  

\begin{abstract}
  On-policy distillation (OPD) is a crucial part of modern language model post-training, allowing practitioners to combine multiple experts into a single model and to train performant small models by distilling from larger teachers. 
  Yet little is known about what a student actually inherits from its teacher with OPD: how much of the teacher's expertise it acquires, how its skills change in domains it is not distilled on, and how both depend on the teacher.
  We present a rigorous study of OPD in a realistic experimental setting, that tests \emph{recovery} of the teacher's expertise in the
  distilled domain, \emph{transfer} of the teacher's expertise in domains the student never sees, and
  \emph{forgetting} of skills that neither the teacher nor the distillation data covers. 
  Across two model families, three domains, RL and SFT teachers, and single and multi-teacher setups we find that students \emph{recover} over 95\% of the teacher's expertise; without seeing a single prompt from it, significantly but partially \emph{transfer} their teachers' expertise in other domains; and show no systematic \emph{forgetting}.
  We find \emph{recovery} is reached early and is maintained as training continues, \emph{transfer} grows with additional steps, and longer training does not cause \emph{forgetting}. We confirm that our findings hold for multi-teacher distillation, distillation from SFT teachers, and distilling across model sizes. We conclude that OPD is a sample-efficient and robust method, and practitioners can safely scale OPD without trading away students' other capabilities.

\end{abstract}

\section{Introduction}

\begin{figure*}[t]
  \centering
  \includegraphics[width=\textwidth]{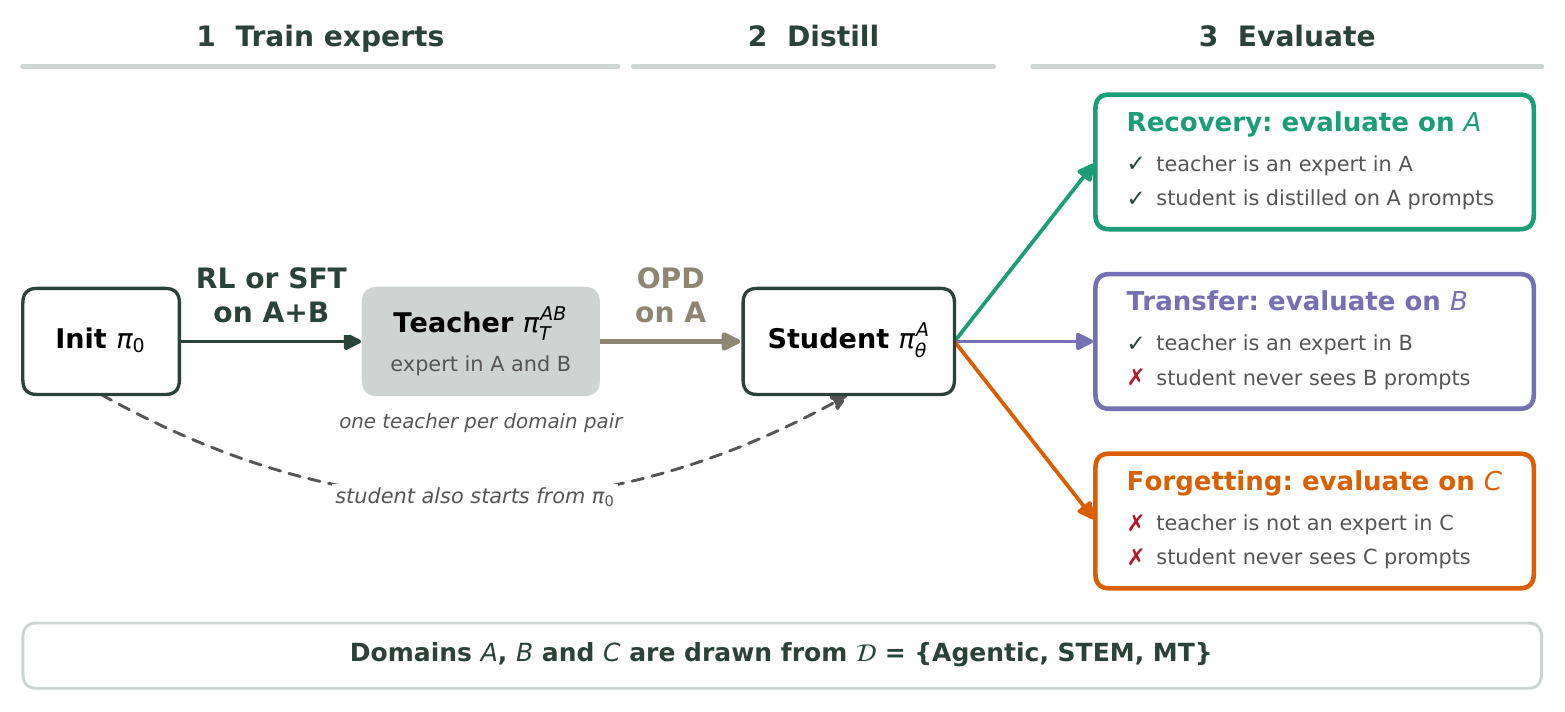}
  \caption{\textbf{Experimental setup for recovery, transfer and forgetting.} An expert teacher
    $\pi_T^{AB}$ is trained with RL or SFT from the initial model $\pi_0$ on two domains $A$ and $B$. A student $\pi_\theta^A$, also
    initialized from $\pi_0$, is distilled from the teacher with OPD on prompts from $A$ only, and is evaluated on
    a task from $A$ (\emph{recovery}), on a task from teacher's other domain $B$ (\emph{transfer}) and on a task from the held-out domain $C$ (\emph{forgetting}). The set of domains of expertise is \{Agentic, STEM and MT\}.}
  \label{fig:setup}
\end{figure*}
Training a single model to be competent in many domains at once is expensive and brittle; a unified training run has to balance data and compute across domains, and a regression in one domain can force the whole run to be repeated.
Modern post-training pipelines therefore often train separate domain experts and then merge them \citep{cohere2025commandaenterprisereadylarge} or distill them into a single (student) model \citep[][inter alia]{coreteam2026mimov2flashtechnicalreport} which is trained to the experts' predicted probabilities over next tokens (soft labels).

On-policy distillation \citep[OPD;][]{agarwal2024onpolicy} has been adopted as a standard step for such consolidation efforts in large-scale post-training pipelines \citep{Bai2026KimiKO, ma2026mopdmultiteacheronpolicydistillation, mistralai2026mistrallarge4}.
OPD is an on-policy training regime that samples rollouts from a student and uses soft-labels from a teacher model to supervise the student. It is also used in a multi-teacher form \citep[MOPD;][]{Bai2026KimiKO, ma2026mopdmultiteacheronpolicydistillation}, where a collection of teachers with different expertise provide soft-labels as training signals to yield a single model with multiple expertises.

In practice, OPD is used to learn from experts whose skills span several domains, since multi-task training benefits from shared representations \citep{caruana1997multitask}, yet the student is distilled on a set of prompts with limited coverage.
While OPD has been adopted widely, the community lacks a systematic study of what a student actually inherits from its teacher. Prior work on OPD only evaluates the student on the task used for distillation \citep{agarwal2024onpolicy, gu2024minillm}, work on forgetting compares reinforcement learning (RL) with supervised fine-tuning (SFT) on a single model rather than distillation from a teacher \citep{shenfeld2026rls, chen2026retaining, lai2026reinforcement}, and \citet{cloud2025subliminallearninglanguagemodels} show that distillation can pass on teacher traits absent from the data. However, none of these quantify how much of a teacher's \textit{overall} expertise is passed on.
Setting up large-scale OPD runs involve decisions that are currently not informed by research: which domains to distill on, how many prompts each domain needs, and whether the student loses capabilities that neither the teachers nor the distillation data covers, whether and how much of the teachers' capabilities transfer to the students.

We study OPD through the lens of \emph{recovery}, \emph{transfer} and \emph{forgetting}:
we define \emph{recovery} as the fraction of a teacher's expertise gained by a student when distilled on that domain; \emph{transfer} as the fraction of a teacher's expertise gained by a student when distilled on a different domain; and \emph{forgetting} as percentage loss of expertise on a domain that was targeted neither in expert training nor distillation. 
We replicate a realistic use case of OPD, training a set of experts on a carefully selected set of domains, then distill them into student models using data from those domains. Our experimental setup, shown in \Cref{fig:setup}, is designed to isolate the effects of OPD from confounding factors such as overlapping expertise in the training sets and differences in model capacity. For most of our experiments, teachers and students share the same initialization to avoid imbalance, and the three domains are chosen to overlap minimally. We find that:

\begin{itemize}
  \item \textbf{OPD \emph{recovers} the teacher's expertise.} Students recover 97\% of the experts' gain in the domain they are distilled on, and are not significantly worse than the experts (\Cref{sec:rq123}).
  \item \textbf{OPD \emph{transfers} about half of the teacher's secondary expertise.} Without seeing a single prompt from a multi-expertise teacher's other domain, students gain 55\% of the experts' gain on that domain (\cref{sec:finding_transfer}).
  \item \textbf{OPD does not induce \emph{forgetting}.} Students stay above their initialization on domains that neither the teacher nor the distillation data covers (\Cref{sec:finding_forgetting}).
  \item \textbf{Recovery is realized early, while transfer keeps growing with training.} Recovery plateaus within 100 steps, transfer grows by 5.6\% per doubling of distillation tokens, and no forgetting effect is observed over 400 training steps (\Cref{sec:finding_scaling}).
  \item \textbf{A few thousand in-domain prompts are enough to recover an expertise.} About 3k in-domain prompts recover 93--98\% of the teacher's gain, and the number of prompts, rather than tokens, rollout length or domain difficulty, sets how much data is needed (\Cref{sec:finding_data}).
  \item \textbf{Robustness to other settings.} We show robustness of our findings for \emph{recovery}, \emph{transfer} and \emph{forgetting} across a wide range of realistic settings. We show that our findings hold across multiple
  model families, multiple domains, multiple teacher training recipes, single- and multi-teacher distillation, a
  range of data mixes, and long training runs (\Cref{sec:robustness}).
\end{itemize}

\section{Background}
\paragraph{On-policy distillation}
Knowledge distillation \citep{hinton2015distillingknowledgeneuralnetwork} uses a teacher model's logits as soft labels to supervise weaker models (students).  Typically, distillation uses rollouts from teachers to supervise the students with either optimizing the forward Kullback-Leibler (KL) divergence \citep{kim-rush-2016-sequence, adhikari-etal-2020-exploring} or simply optimizing the cross-entropy loss over the teacher rollouts \citep{alpaca, vicuna2023, peng2023instructiontuninggpt4}. 
Given a student $\pi_\theta$, OPD samples responses
$y \sim \pi_\theta(\cdot \mid x)$ to prompts $x \in \mathcal{X}$, and minimizes the reverse KL divergence to a frozen teacher $\pi_T$ at every token, giving a loss
\begin{equation}
  \begin{split}
    \mathcal{L}_{\mathrm{OPD}}(\theta) = {} & \mathbb{E}_{x \sim \mathcal{X},\, y \sim \pi_\theta(\cdot \mid x)}
    \Bigg[ \frac{1}{|y|} \sum_{t=1}^{|y|} \\
    & D_{\mathrm{KL}}\big(\pi_\theta(\cdot \mid x, y_{<t}) \,\big\|\, \pi_T(\cdot \mid x, y_{<t})\big) \Bigg] ,
  \end{split}
  \label{eq:opd}
\end{equation}
\begin{equation}
  D_{\mathrm{KL}}(q \,\|\, p) = \sum_{v \in \mathcal{V}} q(v) \log \frac{q(v)}{p(v)} .
  \label{eq:kl}
\end{equation}

 \citet{agarwal2024onpolicy} and \citet{gu2024minillm} show that OPD recovers much of the teacher's performance, but only evaluate on the domain used for distillation. Thereafter, OPD has been extended successfully to large-scale post-training as a crucial step in the training pipeline \citep{ma2026mopdmultiteacheronpolicydistillation, yang2026nemotroncascade2posttrainingllms, coreteam2026mimov2flashtechnicalreport} which makes understanding the behaviour of OPD of paramount importance. 
OPD has also been used without a separate teacher: in self-OPD, the student conditioned on privileged information provides the soft-labels for updating itself with improved capabilities \citep{zhao2026selfdistilled}.

\paragraph{Transfer}
In multi-task learning settings, training on one task can improve performance on others by learning shared representations
\citep{caruana1997multitask} often referred to as transfer learning. A similar behaviour is seen with large language models (LLMs) where instruction tuning across many tasks leads them to generalize better \citep{wei2022finetuned}. In post-training,
transfer depends on the training method. RL tends to generalize beyond its training distribution while SFT tends to
memorize \citep{chu2025sft}. \citet{huan2026does} show that RL training on math tasks improves models' performance on other domains, unlike SFT.
Offline distillation can also confer traits of the teacher that are absent from the training data
\citep{cloud2025subliminallearninglanguagemodels}. Prior work on OPD evaluates the student on the distillation
task; whether OPD also transfers the teacher's expertise in domains the distillation prompts do not cover has not
been studied.

\paragraph{Forgetting}
Training on a new task can degrade capabilities the model had before, known as catastrophic forgetting
\citep{mccloskey1989109, kirkpatrick2017}. Language models forget during continual fine-tuning
\citep{luo2025empiricalstudycatastrophicforgetting}, preference tuning lowers performance on some benchmarks \citep{ouyang2022}, and
fine-tuning on benign data can erode safety behaviour \citep{qi2024finetuning}. Recent work finds that RL forgets
less compared to SFT \citep{lai2026reinforcement, shenfeld2026rls, chen2026retaining}. \citet{shenfeld2026rls} relate
forgetting to the KL divergence of the trained policy from the initial one, and \citet{chen2026retaining} attribute
the robustness of RL to on-policy data: when the initial policy has several modes, minimizing the reverse KL learns
the target without moving the probability mass on the others. OPD trains on on-policy data with a reverse KL
objective (\Cref{eq:opd}), and has been used to restore capabilities lost during fine-tuning
\citep{lu2025onpolicydistillation}. 

\begin{figure*}[t]
  \centering
  \includegraphics[width=\textwidth]{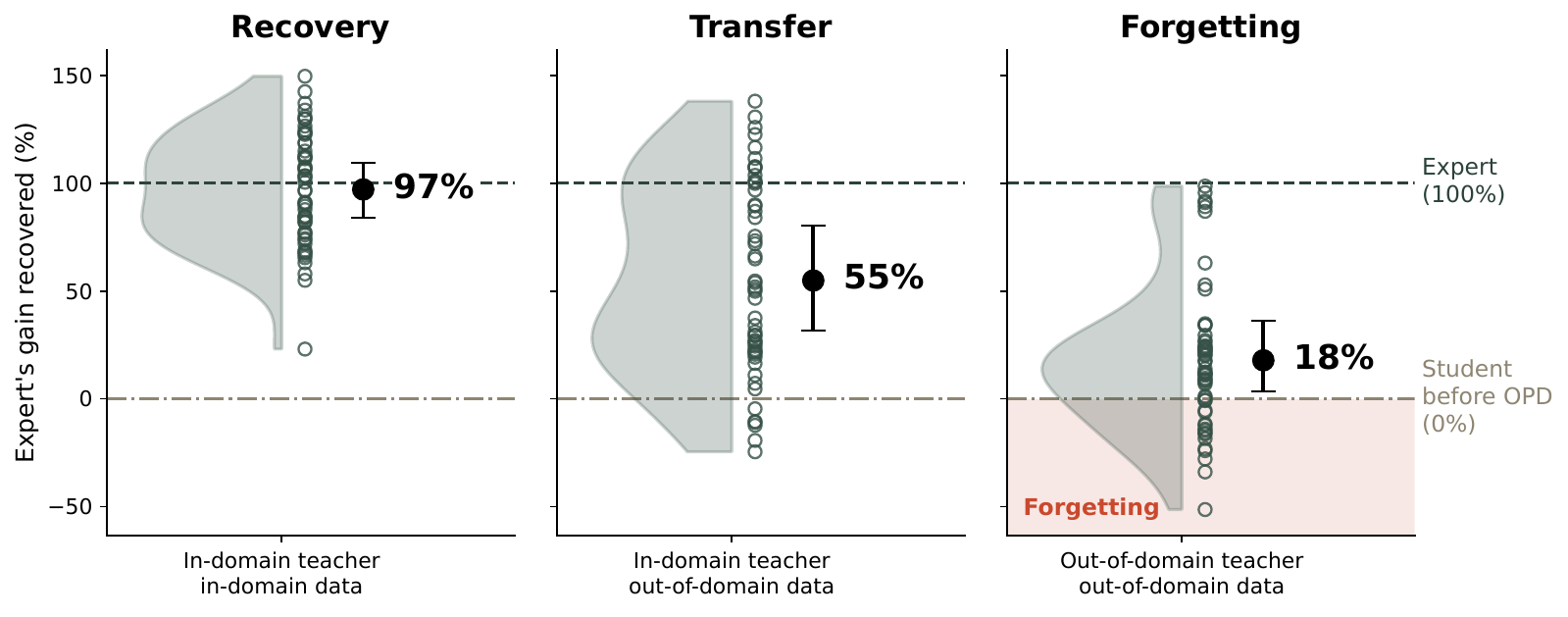}
\caption{\textbf{Recovery, transfer and forgetting.}
    Each point is a student checkpoint's gain $G_d$ (\Crefrange{eq:norm}{eq:ref}), where the 0\% line is student score before OPD $S_d(\pi_0)$, and the 100\% line is the mean
    of the experts in the evaluated domain $\bar{S}_d$. Each panel plots $G_d(\pi)$ for 12 student runs at a range with evaluations across the 3 domains.  A thorough breakdown across models and domains in is in the appendix (\Crefrange{fig:app_rq123_model}{fig:app_rq123_abs_agentic}). 
    (a)~\emph{Recovery}~(left) $G_A(\pi_\theta^A)$ is over 90\% of experts' capability gain on the domain the students are distilled on. (b)~\emph{Transfer}~(center) $G_B(\pi_\theta^A)$ to the teacher's other domain is partial and upto half of the experts' capability gain (c)~\emph{Forgetting}~(right) $G_C(\pi_\theta^A)$ does not systematically take place on the held-out domain.
     The red area marks students below their initialization performance.
}

  \label{fig:rq123}
  \phantomsubcaption\label{fig:rq1_recovery}
  \phantomsubcaption\label{fig:rq2_transfer}
  \phantomsubcaption\label{fig:rq3_forgetting}
\end{figure*}
\section{Methodology}
\label{sec:method}

\subsection{Expert training}
\label{subsec:experttrain}
\begin{figure*}[t]
  \centering
\includegraphics[width=\textwidth]{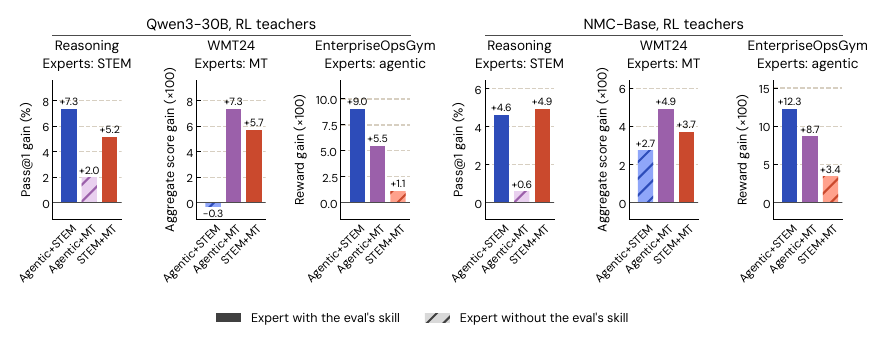}
  \caption{\textbf{Expert performance.}
    Performance gain over the initialization of the three RL experts on each evaluation benchmarks, for
    \qwen (left) and \nmc (right). Teachers are trained on two of \{Agentic, STEM, MT\}:
    Agentic+STEM, Agentic+MT, STEM+MT. The $y=0$ line marks the initialization. Solid bars are
    the models trained on the evaluation's domain (experts) whereas the hatched bar is the model that is not an expert. For every domain, the experts outperform both the initialization and the non-expert. We ensure same conditions for SFT experts in \cref{sec:rob_sft}.}
  \label{fig:experts}
\end{figure*}
We first train experts with shared expertise on all pairwise combinations from 3 different domains, agentic, STEM and machine translation (MT), $\mathcal{D} = \{\text{agentic}, \text{STEM}, \text{MT}\}$. Each domain $d$ has training prompts $\mathcal{X}_d$ and corresponding domain-specific evaluations that provide scores $S_d(\pi)$. For a given family of models, we train an expert $\pi^{AB}_T$ on every pair of domains $\{A, B\} \subset \mathcal{D}$ on data $\mathcal{X}_{AB} = \mathcal{X}_A \cup \mathcal{X}_B$ using clipped importance sampling weight policy optimization \citep[CISPO, \cref{sec:app_cispo},][]{minimax2025minimaxm1scalingtesttimecompute}. 
This setting yields us 3 joint experts, namely: STEM + MT, Agentic + STEM and Agentic + MT. 
For each expert, $C$ denotes the third (unused) domain of $\mathcal{D}$ (\Cref{tab:setup}).
We also train SFT-based experts to analyse the trends for experts trained with different recipes than RL (\cref{sec:rob_sft}), but all experts are trained using RL unless explicitly stated otherwise.

\subsection{Student training}
The experts described in \Cref{subsec:experttrain} are used as teachers in OPD. From each multi-expertise teacher $\pi^{AB}_T$, we distill two students $\pi_\theta^A$ and $\pi_\theta^B$ where $\pi_\theta^A$ is distilled only on the prompts of one of its domains of expertise, $\mathcal{X}_A$. This yields us 6 different students from the 3 teachers. In our setting, a student starts from the same base model as the teachers, i.e. $\pi_0$, and optimizes \Cref{eq:opd}. Having a shared base model for the teachers and the students allows us to systematically isolate OPD's effects.

To compare domains with different evaluation metrics and different model families, we report the score of a model $\pi$ on an evaluation domain $d \in \mathcal{D}$ as the share of the experts' gain over the initialisation that it achieves defined as $G$,
\begin{equation}
  G_d(\pi) = 100 \times \frac{S_d(\pi) - S_d(\pi_0)}{\bar{S}_d - S_d(\pi_0)},
  \label{eq:norm}
\end{equation}
\begin{equation}
  \bar{S}_d = \frac{1}{|\mathcal{E}_d|} \sum_{T \in \mathcal{E}_d} S_d(\pi_T),
  \label{eq:ref}
\end{equation}
where $\mathcal{E}_d$ is the set of the two experts trained on $d$. $G_d = 0\%$ matches the student before distillation $\pi_0$ and $G_d = 100\%$ matches the experts. Using the experts' mean puts all three settings on one scale, allowing for fair comparison between different domains. For more details on training and hyperparameters, please refer to~\cref{sec:training_hyperparams} in the Appendix.

\paragraph{Recovery, transfer and forgetting}
The three settings differ only in the domain the student is evaluated on (\Cref{tab:setup}):
\begin{equation}
  \mathrm{rec} = G_A(\pi_\theta^A), \quad \mathrm{tr} = G_B(\pi_\theta^A), \quad \mathrm{fg} = G_C(\pi_\theta^A).
  \label{eq:settings}
\end{equation}
\emph{Recovery} is measured on the domain the student is distilled on ($A$), \emph{transfer} on the teacher's secondary domain of expertise ($B$), which the student never sees prompts from, and \emph{forgetting} on the domain $C$ that neither the teacher is an expert in, nor the distillation data covers. Values with $\mathrm{fg} < 0$ indicate that the student has degraded on $C$ despite it not being used either for training or distillation.

 \subsection{Models and data}
\paragraph{Models}
We use Qwen3-30B-A3B-Thinking-2507 \citep[][\qwen hereafter]{qwen3technicalreport} and a proprietary model based on the same family as North Mini
Code \citep[][\nmc hereafter]{cohere_north_code_mini}. Both are 30B parameter mixture-of-experts models with around 3B active parameters. Unless otherwise specified, students and teachers share the same base model as initialization $\pi_0$, as in ~\cref{fig:setup}, to avoid any confounding effects coming from model capacity and training data of the models. As a result, exposure to training data and rewards in a particular domain is what makes a model an expert, such that it not only outperforms the base model but also experts in other domains.

We also evaluate distillation across different model sizes (Section~\ref{sec:smaller_student}), specifically from \qwen to Qwen3-4B-Thinking-2507 \citep[][\qwenfourb hereafter]{qwen3technicalreport} to verify that our results transfer across settings. 

\paragraph{Domains and data} We experiment with three domains of expertise, chosen to be diverse, realistic and minimally overlapping: \emph{Agentic} covers terminal tasks, question answering over long PDF
documents, general tool-using agent tasks and enterprise question answering; \emph{STEM} covers mathematics,
code, science question answering and instruction following; and \emph{MT} covers translation.
We use proprietary training data for both SFT and RL experts for each domain, and ensure that a pair-wise expert sees equal number of samples from both of the domains. 
Each domain has its own set of prompts that is used for training experts with RL with verifiable or model-graded rewards, as well as training students with distillation. 

\paragraph{Evaluation Metrics} For each domain we score the models on held-out benchmarks. 
\emph{EnterpriseOpsGym} \citep[agentic, ][]{malay2026enterpriseopsgymenvironmentsevaluationsstateful} is an enterprise-operations agent benchmark designed to evaluate agentic planning in realistic enterprise settings.
\emph{AgentQA} (agentic, \nmc only) is a proprietary English document question answering benchmark requiring tool calls, with questions that are
scored 1--5 by an LLM judge. For STEM we measure \emph{Reasoning} on GPQA-Diamond \citep{rein2024gpqa}
and AIME 2026 \citep{dekoninck2026matharena}.
\emph{WMT24} (MT) is document-level translation on WMT24++ \citep{deutsch-etal-2025-wmt24} into six languages (Arabic,
Bengali, Czech, Hindi, Japanese and Korean), scored with xCOMET-XL \citep{guerreiro-etal-2024-xcomet}. 

\Cref{fig:experts} shows performance for RL-trained experts for a benchmark from all three domains. We ensure that experts in a domain (bold colored bars) outperform non-experts (hatched colored bars) as well as the initial model (gray bar). These two conditions ensure a comparison to a realistic training pipeline and form pre-requisites for exploring our research questions, as we measure each effect as the fraction of the gains of experts recovered by the students over initialization. Additionally, we find low correlation in performance between pairs of domains (\cref{fig:app_heldout_vs_in_domain}), removing a potential confound from our experiments. 

\begin{table}[t]
  \centering
  \caption{Evaluation settings for recovery, transfer and forgetting. The teacher $\pi_T^{AB}$ is an expert in $A$ and $B$, and its student is distilled on $\mathcal{X}_A$. $C$ is the third ``held-out" domain.}
  \label{tab:setup}
  \small
  \setlength{\tabcolsep}{3pt}
  \begin{tabular}{lcccc}
    \toprule
    \textbf{Setting} & \textbf{Teacher trained on} & \textbf{Distilled on} & \textbf{Eval.} & \textbf{Metric} \eqref{eq:settings} \\
    \midrule
    Recovery   & $A+B$ & $A$ & $A$ & $\mathrm{rec} = G_A$ \\
    Transfer   & $A+B$ & $A$ & $B$ & $\mathrm{tr} = G_B$ \\
    Forgetting & $A+B$ & $A$ & $C$ & $\mathrm{fg} = G_C$ \\
    \bottomrule
  \end{tabular}
\end{table}

\begin{figure*}[t]
  \centering
  \includegraphics[width=\textwidth]{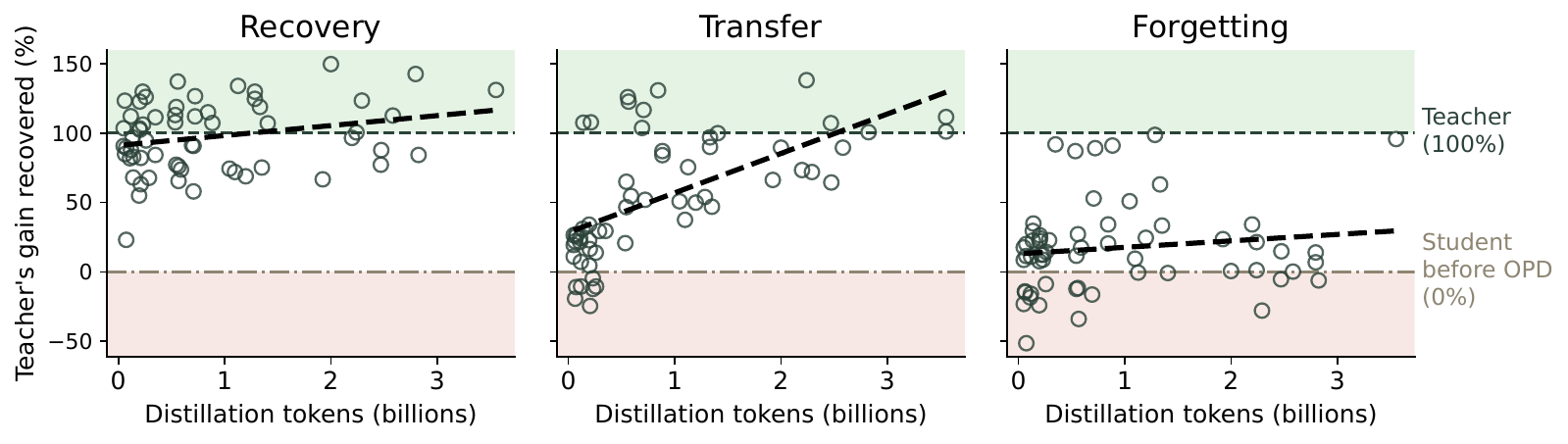}
  \caption{\textbf{Recovery, transfer and forgetting against distillation tokens.}
      Share of the experts' gain recovered against distillation tokens in the three settings of
    \Cref{fig:rq123}.
  Each circle is one student, the green area contains students above their experts, the red area
    contains students below initialization and the black dashed line is a least-squares fit. 
 (a)~\emph{Recovery}~(left) is realized early and remains flat with no signs of overfitting ($r=0.25$, $p=.055$), (b)~\emph{Transfer}~(center) scales with distillation tokens significantly ($r=0.61$, $p<.001$ ) and (c)~\emph{Forgetting}~(right) does not exacerbate any further with scale ($r=0.13$, $p=.31$).
\Crefrange{fig:app_flops}{fig:rq5_outside_expertise} provide further breakdown by domains, models and scaling with training compute in floating-point operations (FLOPs) to show the same trends.
    }
  \label{fig:rq4_tokens}
  \phantomsubcaption\label{fig:rq4_in_domain}
  \phantomsubcaption\label{fig:rq4_other_expertise}
  \phantomsubcaption\label{fig:rq4_outside_expertise}
\end{figure*}

\section{What do students learn from their teachers?}
\label{sec:rq123}
We plot each student checkpoint from step 100 onwards to analyse the distribution of gains of students across domains for the three settings in \cref{fig:setup}. We also report 95\% bootstrap confidence intervals (CIs) from resample runs (2{,}000 resamples), and p-values for one-sample t-tests to report significance of the trends between the students and the 0\% and 100\% baselines accordingly throughout this section.

\subsection{OPD \emph{recovers} expert performance}
We first evaluate the student models on the domain used for distillation, allowing us to check the aggregate behaviour for \emph{recovery} across multiple model families as well as domains.  
\Cref{fig:rq1_recovery} plots a distribution of student checkpoints across all the different in-domain evaluations corresponding to different domains. The $0\%$ line is the performance of the students before any training and the $100\%$ is the average expert performance on the task. We find that students recover 97\% of the experts'
gain (95\% CI $[84, 110]$) across all the 3 domains and both the models, and we find the students to not be significantly worse than the experts ($p=.40$). This means that across domains, OPD leads to near full \emph{recovery} of expert gains and can be used to successfully regain the effects of expert training.
\Cref{app:rq123} splits the \emph{recovery} by model type (\qwen and \nmc) as well as across domains (left panes of \Cref{fig:app_rq123_model,fig:app_rq123_domain}) and show that the trends hold consistent with the aggregate results presented here. In \cref{fig:app_rq123_abs_domain,fig:app_rq123_abs_agentic} we also provide unnormalised scores, split by evaluation metric, for us to conclude that students \emph{recover} their teachers' gains comprehensively across all the domains. 

\subsection{OPD partially \emph{transfers} the teacher's other expertise without explicit training}
\label{sec:finding_transfer}
Prior work has shown transfer of teacher's biases to take place with SFT \citep{cloud2025subliminallearninglanguagemodels} where a teacher's biases are inherently transferred through training on an unrelated data. Here, we quantify the extent of this transfer in a realistic setting and ask whether OPD enables transfer without explicit training in a domain.
\Cref{fig:rq2_transfer} shows a distribution of students' performance on domains they were not distilled on but where the teachers possess the expertise.
We find that on average, students gain 55\% of the experts' gain ($[32, 80]$) on the teacher's other domain, which they were not distilled on. We also find that on average the student is significantly better than its
initialization ($p<.001$), but also trails the experts significantly ($p=.004$). This shows that while there is \emph{transfer} of the teacher's expertise with OPD, it is only partial, as the resulting students are significantly better than their initialization but not as good as the experts. Such a \emph{transfer} can be a double-edged sword in practice as this shows that OPD can lead to students with inherited biases from their teachers or even negative transfer, but can also aid in learning of domains that is beneficial. 
\Cref{app:rq123} splits transfer by student model and by domain (center panes of \Cref{fig:app_rq123_model,fig:app_rq123_domain}) and show that there is partial \emph{transfer} across all the domains for both the models.

\paragraph{\emph{Transfer} is a result of the teacher's skills}
\label{sec:transfer_source}
We also probe whether the transfer comes from the data the students are distilled on, or from the teacher's expertise.
\citet{cloud2025subliminallearninglanguagemodels} show that a student fine-tuned on data generated by a teacher can inherit the teacher's traits even when the data is unrelated to them; we ask whether the same holds for a teacher's \emph{expertise} with OPD.
Our experimental pipeline allows us to effectively probe this, since the same distillation prompts are used with teachers that do (treatment) and do not (control) hold the evaluated expertise.
For example, an Agentic+STEM teacher and an Agentic+MT teacher are each used to distill a student on the same agentic prompts. Both students are evaluated on STEM, which allows us to probe whether the improvements on STEM come from the agentic data used for distillation or from the Agentic+STEM teacher's expertise.
We find that students trained on the same distillation prompts, but with a teacher that lacks the evaluated expertise (control), transfer far less (\Cref{fig:app_matched_control}): the teacher with the expertise (treatment) transfers more in 13 of 14 matched pairs, by 39 points on average for both models (one-sided paired $t$-test, $p=.029$ for \qwen and $p=.005$ for \nmc). We also show that a teacher transfers much more in its domain of expertise compared to domains outside its expertise (\cref{fig:app_control}). The \emph{transfer} is therefore carried by the teacher's expertise, not by the distillation prompts alone. This significant partial transfer from teachers demands that practitioners be mindful both of the distillation data-mix \textit{and} the teachers' training objective when consolidating experts into a single student model.

\subsection{OPD does not systematically induce \emph{forgetting}}
\label{sec:finding_forgetting}
An OPD pipeline involves (at least) two stages of training: expert training from a base model, followed by OPD to transfer expertise to a student. Our motivation to check for \emph{forgetting} is to check whether there are any degradation on domains we did not train for across both the stages.
We evaluate the same students on the domains that are neither covered by the teacher's expertise nor by the distillation data
(\Cref{fig:rq3_forgetting}). 
For domains that the teachers are not an expert in, we find the students do not face any significant forgetting after; the mean normalised performance is 18\% ($[3, 36]$), and
the student is not significantly worse than its initialization ($p=.96$) on average. We also find that only 29\% of the points fall below
initialization. 

We note that, far from inducing forgetting, OPD seems to \textit{improve} the performance of the student model on the held-out domain (one-sided $p=.041$ for being above initialization). 
This is likely due to the difficulty in identifying truly independent tasks, and training on one expertise likely leads to (small) improvements across all tasks. For example, learning to follow instructions in one domain will improve the models ability to follow instructions across \textit{all} domains.
Furthermore, the students are also not significantly different from their non-expert teachers on the held-out task ($p=.50$).
To test a capability that none of the domains cover, we also evaluate the \nmc students on TruthfulQA \citep{lin-etal-2022-truthfulqa}; students change by $+0.7$ points on average (95\% CI $[-0.2, 1.6]$) and are not significantly below their initialization ($p=.91$), similar to their teachers ($+0.9$ points) (\Cref{fig:app_truthfulqa_violin}).
\Cref{app:rq123} splits forgetting by student model and by domain (\Cref{fig:app_rq123_model,fig:app_rq123_domain}) and compares students with their own teacher (\Cref{fig:app_own_teacher}), and show that there is no systematic forgetting that is incurred by OPD across domains and models.

\begin{figure}[t!]
  \centering
  \includegraphics[width=\columnwidth]{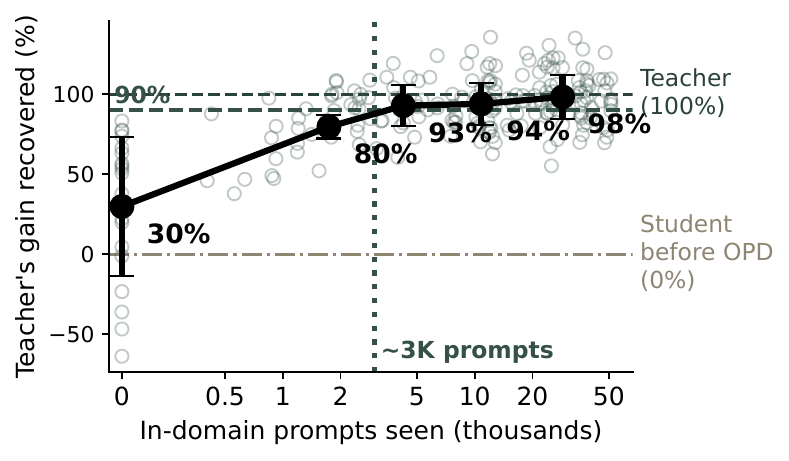}
  \caption{\textbf{Recovery against in-domain prompts seen.}
    Share of the teacher's gain recovered by student checkpoints against the number of in-domain prompts seen. Gray circles are performances of range of checkpoints of all the data mixes, black points and labels are gain means binned by number of prompts, with 95\% t-intervals. Across all the data-mix ratios, number of steps, and for all the three domains, $\sim$3k in-domain prompts lead to 90\% recovery of the teachers' gain.}
  \label{fig:rq5_prompts}
\end{figure}

\begin{figure}[t!]
  \centering
  \includegraphics[width=\columnwidth]{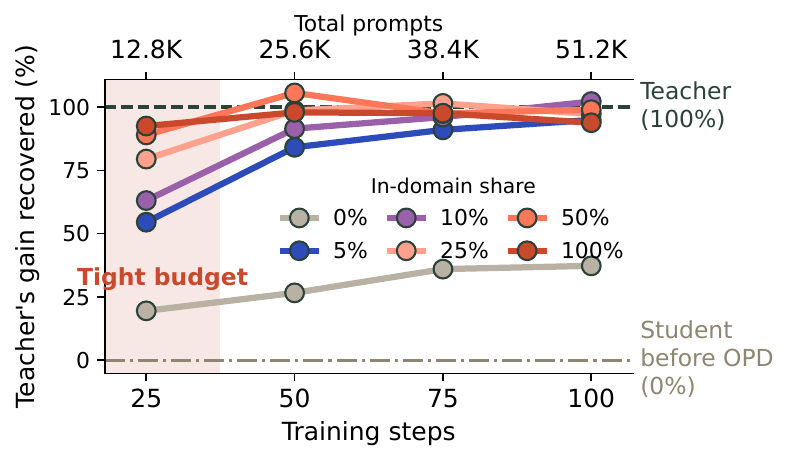}
  \caption{\textbf{Recovery at each training budget by in-domain data share.}
    Share of the teacher's gain recovered against training steps (top axis: total prompts, 512 per step), one line
    per in-domain share of the training prompts. Points are means over the six skill/teacher pairs. The red area
    marks the tight budget of 25 steps. Recovery scales with in-domain share only when the budget or total number of prompts are constrained.}
  \label{fig:rq5_steps}
\end{figure}

\Cref{fig:rq123} presents all findings from this section side by side. In summary, OPD \emph{recovers} the teacher's expertise in the
distilled domain, \emph{transfers} roughly half of the teacher's secondary expertise, and does not cause systematic \emph{forgetting} for domains outside of the teachers' expertise.

\section{How do these effects change with scale?}
\label{sec:finding_scaling}

We next consider the effects of increased training steps on \emph{recovery}, \emph{transfer} and \emph{forgetting}. In these experiments, we train the students with OPD for up to 400 steps and evaluate the intermediate checkpoints for all the three domains. We then plot the students' performance normalized by the gains of experts over the initialization against number of distillation tokens during training (\Crefrange{fig:rq4_in_domain}{fig:rq4_outside_expertise}). Points in the green area are students that
beat the corresponding experts and the ones in the red area fall below their initialization (forgetting). Note that for \emph{recovery} and \emph{transfer}, the teachers are the experts in the domain and for \emph{forgetting}, teachers and experts differ.
As in \Cref{sec:rq123}, we use checkpoints from step 100 on with CIs from resampling runs. We report the Pearson correlation over checkpoints and, within runs, measure the slope of recovery against $\log_2$ of distillation tokens, tested across runs with a t-test.

\subsection{\emph{Recovery} is realized early and does not degrade}
\Cref{fig:rq4_in_domain} shows that the students \emph{recover} the experts' performance early on in the training and do not degrade thereafter, suggesting no overfitting effect from OPD on in-domain tasks. 
This results in a flat trend as we increase tokens for OPD, with Pearson $r=0.25$, $p=.055$ and within runs an average of $+2.7\%$ change per doubling of tokens, $p=.21$. These results show that training longer will not yield substantial recovery benefits with OPD as most of the gains from the experts are already covered in the initial stages of training.
This is also supported by the training loss as well as the student entropy, which plateaus within about 50 steps and stays constant thereafter (\Cref{fig:training_curve}). 

\subsection{\emph{Transfer} increases as training scales}
As we scale the number of distillation steps, we find that \emph{transfer} of the teacher's other expertise improves. \Cref{fig:rq4_other_expertise} shows that the performance of the students starts near initialization and rises to around the teacher's level during training. Specifically, we see a significant gain in performance for the teacher's secondary expertise with $p<0.001$ and a positive Pearson coefficient of $r=0.6$. Furthermore, on average within runs we see a delta of $+5.6\%$ per doubling of tokens with $p=0.010$. We see the same trends of significant partial transfer and within-run doubling rate across all the domains and models tested, with a full break-down presented in the appendix (\Crefrange{fig:app_flops}{fig:rq5_outside_expertise} and \Cref{tab:app_token_doubling}).

Note that our analysis here is for only up to 3-4 billion tokens of OPD, and we do not claim that the linear trend is expected to continue outside this range, or that the student will significantly outperform the teacher with more training steps. 
While the transfer phenomenon is beneficial for expertise we may want to transfer but are unable to explicitly target, it can have potential negative effects if the teacher contains unwanted biases; these negative properties will be inherited by the student, despite not being explicitly included in the distillation data. 

The scaling of transfer with distillation tokens is consistent with gradient descent based learning fitting strong components before weaker ones \citep{saxe2014exactsolutionsnonlineardynamics}. As a result, when distilling from an expert $\pi^{AB}_T$ on $A$ prompts, recovery on $A$ is realized first followed by transfer on $B$. We leave a theoretical investigation of transfer scaling to future work.

\subsection{Increased steps does not induce more \emph{forgetting}}
We test for forgetting of capabilities outside the teacher's expertise or the domain of the data used for distillation as we scale OPD training (\Cref{fig:rq4_outside_expertise}). As OPD training scales no systematic forgetting takes place as training progresses, with a Pearson coefficient of $r=0.13$ ($p=0.31$) indicating no significant correlation between training steps and forgetting. Within runs we notice a change of $+4.6\%$ per doubling of tokens ($p=0.013$). 

This demonstrates that continuing to train on unrelated data will not destroy student capabilities that were not covered by the distillation process. 
\Cref{app:rq4} splits each trend by student model (\qwen and \nmc) and also across the 3 evaluated domains (\Cref{fig:app_tokens_model,fig:app_tokens_domain}) to confirm that in none of the cases is there evidence of significant forgetting with increased training steps (\Cref{fig:app_in_domain_within_run,fig:rq5_outside_expertise}).

\section{What are the limits of sample efficiency of OPD?}
\label{sec:finding_data}
\Cref{sec:rq123,sec:finding_scaling} suggest that OPD is able to \emph{recover} teacher's performance early, and that while there is transfer for the teacher's other expertise outside the domain of the data used for distillation it is only partial as the students lie significantly below the experts but above the initialization. It is natural to then ask, \emph{how much data do we need from each domain to observe recovery for all the domains of the teacher}? This is a crucial factor when curating a data-mix for OPD runs with multi-expertise teachers.
We also ask whether is it the number of prompts, or some other factor such as the length of the outputs based on the domain or training task difficulty that predicts the recovery of students.

\paragraph{Experimental Setup}
For these set of experiments we limit training OPD to $100$ steps as we see recovery saturate thereafter (\Cref{fig:rq4_in_domain}). 
When distilling from a teacher $\pi_T^{AB}$, we draw each prompt from domain $A$ with probability
$\alpha \in \{0, 5, 10, 25, 50, 75, 90, 95, 100\}\%$ and from domain $B$ otherwise.
We train students with OPD from each of the three two-domain RL teachers (STEM+MT, agentic+MT and agentic+STEM) and evaluate them for both of their teacher's domains for all the checkpoints up to 100 steps. This allows us to track recovery as training progresses in a data-mix setting with different limits of the in-domain data present for distillation.
The $\alpha = 0$ mix is the transfer setting of
\Cref{sec:finding_transfer} with checkpoints up to 100 steps.
We calculate 95\% t-intervals over the six skill/teacher pairs, and measure trends over steps with Spearman's $\rho$.

\subsection{3,000 in-domain prompts recover most of the teacher's gain}
Without any in-domain prompts, students recover 30\% of their corresponding teacher's gain on average for up to 100 steps (\cref{fig:rq5_prompts}). We see a gradual increase in recovery as the models see more prompts for a domain. With 0.4--3K in-domain prompts they recover 80\%, still significantly below the
teacher ($p<.001$). However, from about 3K prompts on, mean recovery is 93--98\% and no longer significantly below the
teacher ($p \geq .21$), and the mean crosses 90\% at about 3.5K prompts (\Cref{fig:rq5_prompts}). \Crefrange{fig:app_dm_budget}{fig:app_dm_share_budget} compare across different steps and shares of in-domain data to confirm that after certain number of in-domain prompts, OPD successfully achieves \emph{recovery}. In \cref{fig:app_dm_prompts} we provide a breakdown across all of our teachers and domains to show that a few thousand prompts are enough for recovery.

\subsection{The number of in-domain prompts, not tokens or domain difficulty, is the important quantity}
\label{sec:finding_data_prompts}
\begin{figure*}[t]
  \centering
  \begin{subfigure}{\textwidth}
    \centering
    \includegraphics[width=0.8\textwidth]{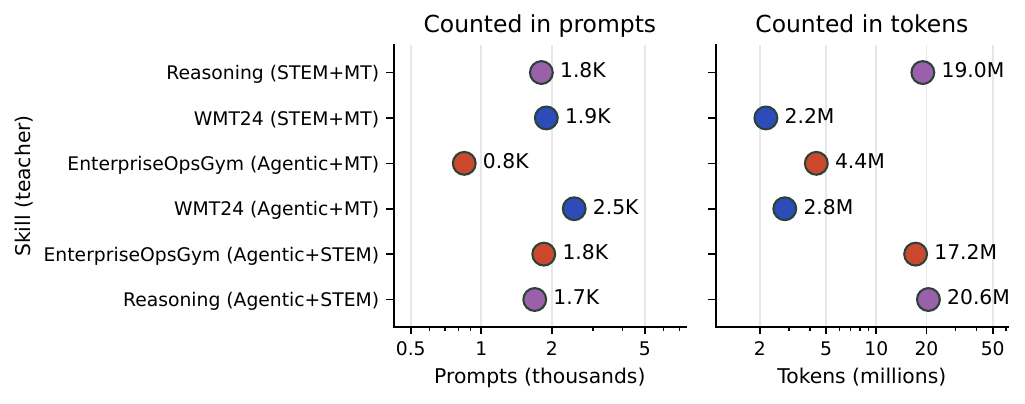}
    \caption{Counted in prompts (left) and tokens (right).}
    \label{fig:rq5_threshold}
  \end{subfigure}
  \par\medskip
  \begin{subfigure}{0.4\textwidth}
    \centering
    \includegraphics[width=\linewidth]{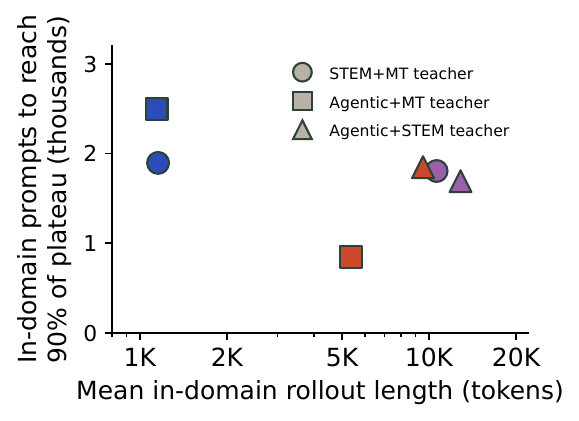}
    \caption{Against mean in-domain rollout length.}
    \label{fig:rq5_rollout}
  \end{subfigure}\hspace{0.08\textwidth}
  \begin{subfigure}{0.4\textwidth}
    \centering
    \includegraphics[width=\linewidth]{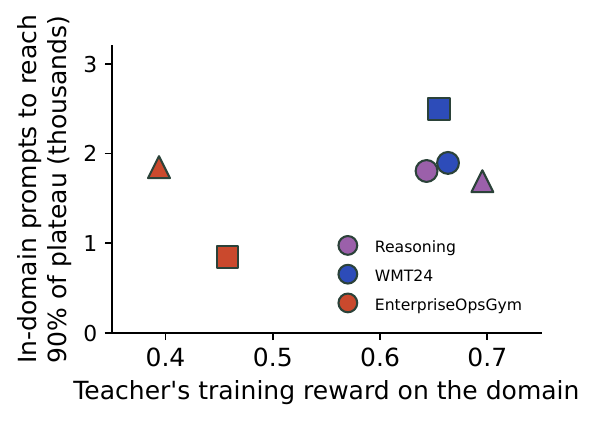}
    \caption{Against the teacher's training reward on the domain.}
    \label{fig:rq5_reward}
  \end{subfigure}
  \caption{\textbf{In-domain data needed to reach 90\% of the student's plateau.} (a) For each domain/teacher pair, the
    fewest in-domain prompts at which a checkpoint from step 50 onward reaches 90\% recovery. Number of prompts provide a much tighter range than number of distillation tokens in data-mix settings for 90\% recovery. In (b) and (c), colour marks the skill and shape the teacher; the teacher's reward
    is its mean training reward on the domain over its last 20 RL steps. Spearman $\rho=-0.66$, $p=.16$ (b) and
    $\rho=0.14$, $p=.79$ (c).}
  \label{fig:rq5_factors}
\end{figure*}

 To probe whether the number of in-domain prompts is a reliable predictor of recovery, we take the fewest in-domain prompts at which a
checkpoint reaches 90\% of the student's highest checkpoint to see whether recovery is predicted by other factors, like number of distillation tokens or task difficulty indicated by training reward. \Cref{fig:rq5_threshold} shows that all six pairs get up to 90\% recovery within 0.85--2.5K prompts, a
$2.9\times$ range. However, the same checkpoints have seen 2.2--20.6M in-domain tokens, a $9\times$ range, which is quite spread out. This indicates that predicting recovery by number of tokens can be much more noisy.
We also find that the number of
prompts needed to get 90\% and above recovery does not correlate with the mean rollout length (\Cref{fig:rq5_rollout}) or the difficulty of the domain for the teacher, measured by its mean training reward
over the last 20 RL steps (\Cref{fig:rq5_reward}). This supports our finding that the number of prompts, across a range of tasks with different reward profiles and requiring varying quantity of rollout tokens, is the
right measure of how much in-domain data a student needs to recover its teacher's expertise.

\subsection{More steps only helps when data is scarce}
\label{sec:finding_data_steps}
 \Cref{fig:rq5_steps} tracks how recovery varies with in-domain share of training data and more training. Each line corresponding to a different share of in-domain prompts with the points being performance of checkpoints at $k$ steps for average domain-specific evaluation. 
For settings with fewer in-domain prompts (like $<10\%$), we observe that training for longer helps recovery. A 5\% share recovers
55\% at step 25 and climbs to 84\%, 91\% and 95\% by step 100. Alternatively, when training for fewer steps ($<50$ steps), we observe that recovery scales with adding more in-domain prompts. Both of these observations further support the results in section \ref{sec:finding_data_prompts}. 

For an in-domain training data share as low as $25\%$, training for longer does not help as \emph{recovery} is already realized by OPD as early as by $50$ steps. Shares of 50\% and 100\% already recover 89\% and 93\% at step 25. From step 75 on, every share of 5\% or more recovers 91--102\% of the teacher's gain. As a result, when curating a data-mix for recovery from multi-expertise teachers, tuning the precise contribution across domains is not crucial as long as there are a few thousand prompts available.

\section{Applicability to other settings}
\label{sec:robustness}
In the results so far, every student has a single teacher, and furthermore the teachers are trained with RL and are of the same family as the student. While this setting allows us to study OPD in isolation, OPD is often applied in multi-teacher settings \citep{ma2026mopdmultiteacheronpolicydistillation} or across models of different sizes \citep{agarwal2024onpolicy}. 
Next, we check whether our findings hold in these settings. 

\subsection{MOPD recovers both teachers' domains and transfers their shared skill}
\label{sec:rob_mopd}
To reproduce a realistic MOPD setting, we use two RL teachers that share one expertise, for example the
agentic+STEM and STEM+MT teachers. The student is distilled on an even mix of prompts from the two domains the
teachers do not share (agentic and MT in this example), and each prompt is scored by the teacher that is an expert in
that domain. We train one student for each of the three teacher pairs, using the \nmc set of experts, and evaluate its checkpoints.
\emph{Recovery} is measured on the two distilled domains (agentic and MT in this example), \emph{transfer} on the shared skill (STEM in this example), for which the student sees no
prompts, and \emph{forgetting} is measured on a fourth domain that none of the teachers are expert in, nor the data contains any useful information about. We use TruthfulQA \citep{lin-etal-2022-truthfulqa}, which none of the experts were trained on. In \cref{fig:app_truthfulqa_vs_in_domain} in the Appendix we confirm validity of TruthfulQA as an appropriate benchmark for evaluating forgetting, as expertise on none of the domains predict expertise on TruthfulQA. 

\begin{figure*}[t]
  \centering
  \includegraphics[width=0.85\textwidth]{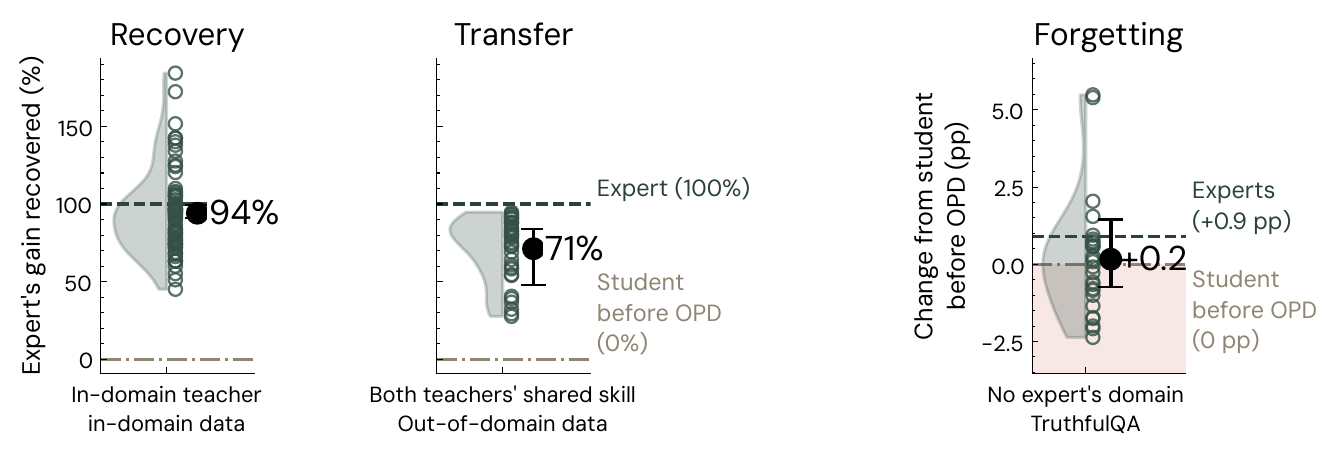}
  \caption{\textbf{Recovery, transfer and forgetting with MOPD.}
    Each point is a checkpoint of an \nmc student distilled from two RL teachers $\pi_T^{AB}$ and $\pi_T^{BC}$ that share the skill $B$, on an even mix of prompts from $A$ and $C$. As in \Cref{fig:rq123}, the 0\% line is the student score before OPD $S_d(\pi_0)$ and the 100\% line is the mean of the experts in the evaluated domain $\bar{S}_d$.
    (a)~\emph{Recovery}~(left) on the two distilled domains is 94\% of the experts' capability gain. (b)~\emph{Transfer}~(center) to the shared skill, for which the student sees no prompts, is 71\% of the experts' capability gain. (c)~\emph{Forgetting}~(right) on TruthfulQA, which none of the teachers is an expert in, is reported as the change in points from the initialization and does not take place ($+0.2$ points).}
  \label{fig:rob_mopd}
\end{figure*}

We observe that all three teachers remain within 2.1 points of the
initialization (with a mean of $+0.9$), so that any measured change in the student reflects forgetting rather than transfer from its teachers.
Since the teachers are essentially unchanged compared to their initialisation, we report forgetting as an absolute change compared to the initialization, rather than the normalised values as in previous sections (as none of the teachers is an expert on TruthfulQA).
\Cref{fig:rob_mopd} shows that MOPD students recover 94\% of the experts' gain on the distilled domains, not significantly
below the experts ($p=.087$). They transfer 71\% of the gain on the shared skill, above the initialization ($p=.012$) but still below the experts
($p=.041$), and show no systematic forgetting on TruthfulQA ($+0.2$ points, $p=.72$). The three effects, reported earlier only for single-teacher OPD, therefore hold in the MOPD setting.

\subsection{Students of SFT teachers recover less and transfer much less}
\label{sec:rob_sft}
\begin{figure*}[t]
  \centering
  \includegraphics[width=0.85\textwidth]{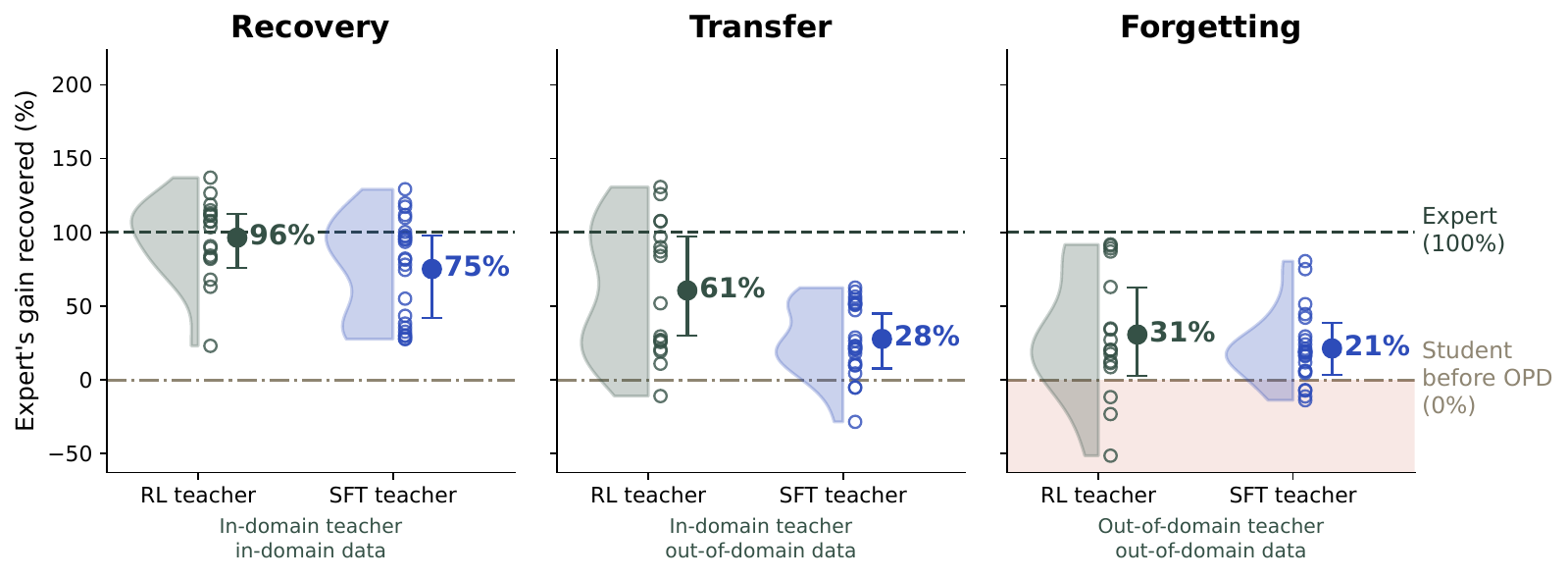}
  \caption{\textbf{Recovery, transfer and forgetting with SFT teachers.}
    Each point is a checkpoint of an \nmc student distilled from either an RL teacher or an SFT teacher trained on the same domains, at steps 100--200. As in \Cref{fig:rq123}, the 0\% line is the student score before OPD $S_d(\pi_0)$ and the 100\% line is the mean of the experts in the evaluated domain $\bar{S}_d$.
    (a)~\emph{Recovery}~(left) is 75\% of the experts' capability gain for students of SFT teachers, against 96\% for students of RL teachers. (b)~\emph{Transfer}~(center) is 28\% of the experts' capability gain for students of SFT teachers, against 61\% for students of RL teachers. (c)~\emph{Forgetting}~(right) does not take place systematically for either teacher (21\% and 31\% above initialization).}
  \label{fig:rob_sft}
\end{figure*}

We repeat the experiments of \Cref{sec:rq123} with \nmc teachers trained with SFT instead of RL on the
same domains, keeping the six teacher and data configurations. As opposed to RL, SFT training is not on-policy and yields experts of different nature \citep{chu2025sft, shenfeld2026rls, jin2025rlpanaceamirageunderstanding}. 
We compare students between steps 100-200 distilled from RL and SFT teachers\footnote{The RL-teacher values differ from \cref{fig:rq123}, which pools both student models and all checkpoints from step 100 onwards.}. The students of SFT teachers \emph{recover} 75\% of the experts' gain, and \emph{transfer} 28\% (\Cref{fig:rob_sft}). Note that these numbers are not as high as for students of RL teachers since the OPD training for students and the RL training for experts share the set of prompts used for training. As with the RL experiments, we do not find significant forgetting when distilling from SFT teachers with a mean of 21\% and $p=0.94$ vs initialization. While the mean gains are lower for recovery and transfer, the condition for partial \emph{transfer} remain i.e. the students from SFT teachers are
above initialization with $p=.034$ but below the experts with $p<.001$. 

\subsection{The findings hold when distilling across model sizes}
\label{sec:smaller_student}
We extend our experiments to the setting where the teachers and the students are of different sizes. We use the \qwen  experts as before, and distill into a \qwenfourb student. \Cref{fig:rob_smaller} shows that recovery is below 100\% owing to the comparatively reduced model capacity, but we nonetheless see the same patterns as before with evidence of partial transfer and no significant forgetting. 

\begin{figure*}[t]
  \centering
  \includegraphics[width=0.85\textwidth]{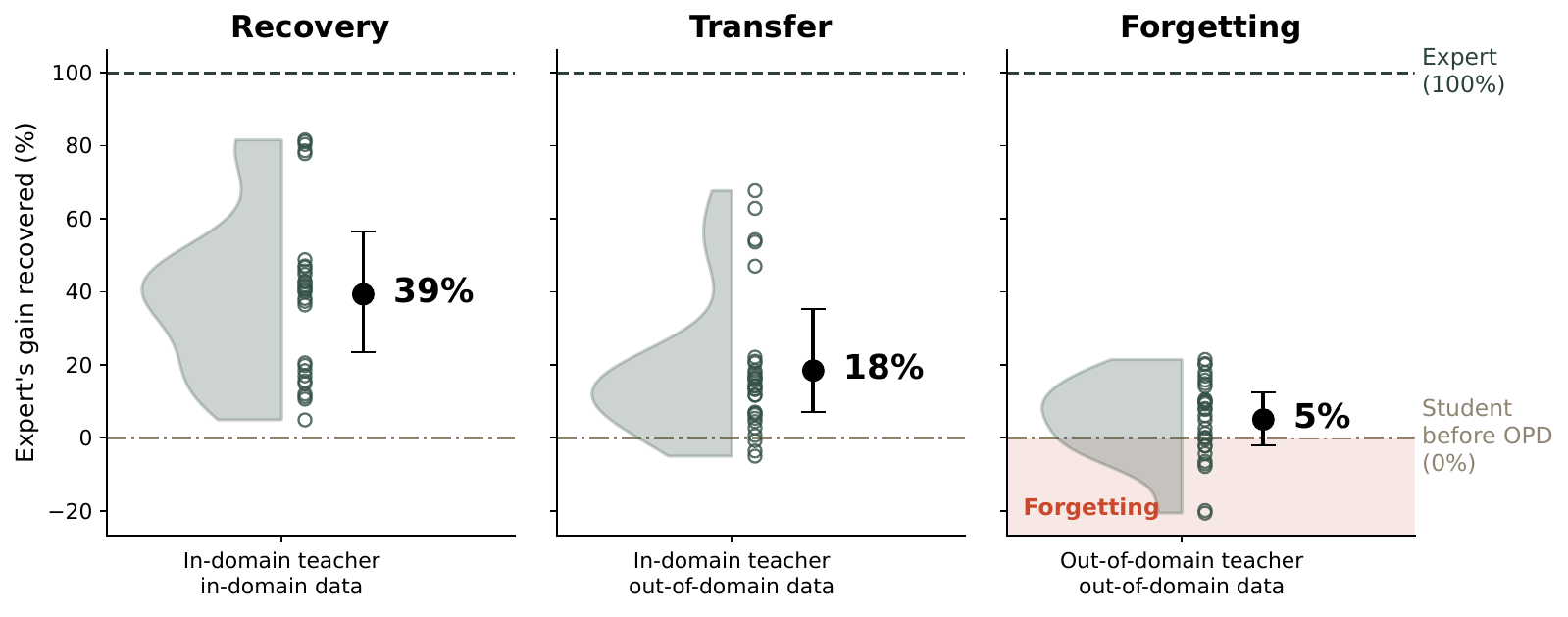}
  \caption{\textbf{Recovery, transfer and forgetting with a smaller student.}
    Each point is a checkpoint of a \qwenfourb student distilled from the \qwen RL experts. As in \Cref{fig:rq123}, the 0\% line is the student score before OPD $S_d(\pi_0)$ and the 100\% line is the mean of the experts in the evaluated domain $\bar{S}_d$.
    (a)~\emph{Recovery}~(left) is 39\% of the experts' capability gain. (b)~\emph{Transfer}~(center) is 18\% of the experts' capability gain. (c)~\emph{Forgetting}~(right) does not take place (5\% above initialization).}
  \label{fig:rob_smaller}

  \label{fig:rob_smaller}
\end{figure*}
\subsection{Comparison with offline distillation}
\label{sec:offline_distillation}
\begin{figure*}[t]
  \centering
  \includegraphics[width=0.85\textwidth]{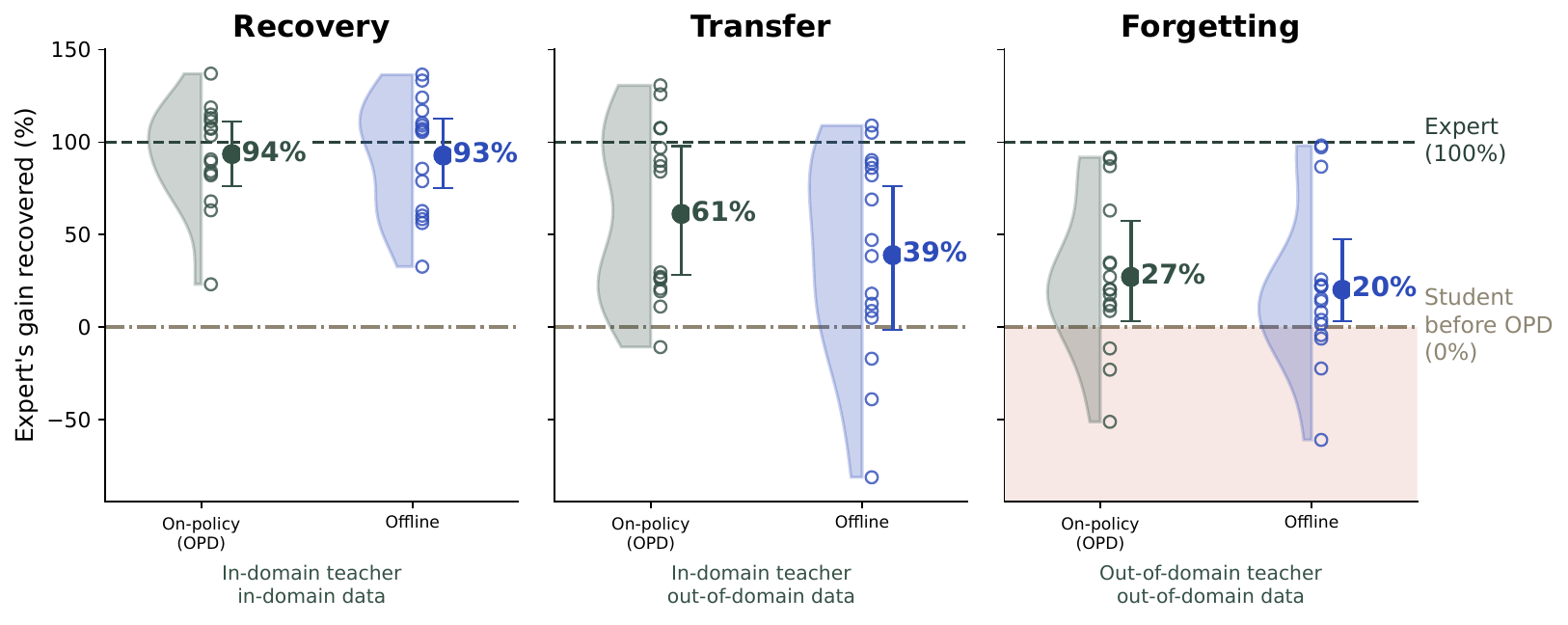}
    \caption{\textbf{Recovery, transfer and forgetting with offline distillation.}
    Each point is a checkpoint of an \nmc student distilled from the RL teachers either with OPD or with offline distillation on the teachers' samples for the same prompts, over steps 100--150. As in \Cref{fig:rq123}, the 0\% line is the student score before OPD $S_d(\pi_0)$ and the 100\% line is the mean of the experts in the evaluated domain $\bar{S}_d$.
    (a)~\emph{Recovery}~(left) is 94\% of the experts' capability gain with OPD, against 93\% with offline distillation. (b)~\emph{Transfer}~(center) is 61\% of the experts' capability gain with OPD, against 39\% with offline distillation. OPD transfers more in 12 of the 16 matched checkpoints with significant improvement over initialization  on the teacher's secondary expertise as opposed to offline distillation. (c)~\emph{Forgetting}~(right) does not take place with either method (27\% and 20\% above initialization).}
  \label{fig:rob_offline}

\end{figure*}

Finally, we evaluate ``offline'' distillation where samples are drawn from the expert models for the same prompts as in OPD and a standard cross-entropy loss on the completions is used as the training objective \citep{kim-rush-2016-sequence}. For these set of experiments, we use the \nmc models. Over steps 100-150
(\Cref{fig:rob_offline}), offline students recover as much as OPD students (93\% against 94\%). However, they transfer less
(39\% against 61\%) as transfer is significantly above initialization for OPD ($p=.015$) but not for offline distillation
($p=.093$). Neither method forgets ($p \geq .91$ for being below initialization). Comparing each OPD checkpoint with the offline checkpoint of the same teacher, prompts, task and step, OPD \emph{transfers} more in 12 of the 16 matched checkpoints (median $+10$ points, with a significant $p=.044$ for two-sided Wilcoxon signed-rank test), while \emph{recovery} and \emph{forgetting} do not differ significantly. We believe that the richer training signal given by OPD coupled with the exposure bias when doing offline distillation \citep{bengio2015exposurebias} leads to increased transfer, in line with the findings from \citet{cloud2025subliminallearninglanguagemodels}. 

\subsection{Limitations}

We note that our definition of transfer (where an expert has two orthogonal domains of expertise, one of which is used during distillation) is one possible option along a continuum; we could consider the case where the domains are overlapping (e.g., different programming languages within a common coding task) or where the expert is trained on one domain only (but acquires general problem-solving abilities). The definition in this paper was selected to minimise potential confounds and be as informative as possible under resource constraints.

We do not consider the case where the teacher is not strictly stronger than the student, an undesirable situation that may nonetheless arise during real model training. However, initial experiments indicated that our findings still hold, and the student would recover and transfer any \textit{negative} properties of the teacher as well as the positive.

\section{Conclusion}
In this work, we studied \emph{recovery}, \emph{transfer} and \emph{forgetting} in OPD through extensive and targeted experiments. Our study
covers three domains, two 30B model families as well as one smaller student, and training up to a few billion tokens. We find that
students distilled on a teacher's domain recover its expertise (97\% of the experts' gain), inherit about half of the
teacher's other expertise without seeing any of its prompts (55\%), and do not fall below their initialization on
domains that neither the teacher nor the data covers. With more training, recovery is reached early and stays,
transfer grows with the number of distillation tokens, and no systematic forgetting appears. Recovery needs little
data; about 3K in-domain prompts recover most of the teacher's gain, and the number of prompts, rather than tokens,
rollout length or domain difficulty, sets how much data is needed. The same picture holds with multiple teachers,
for both student models and for a smaller student, while students of SFT teachers and offline distillation transfer
less.

For practitioners, this means that a few thousand prompts per domain are enough to consolidate an expert's skill
with OPD, and that a student also picks up skills of its teacher for which no training data is available. The same
mechanism can potentially carry unwanted behaviour of the teacher into the student; we leave more detailed analysis to future work. 

\clearpage
\bibliography{example_paper}
\bibliographystyle{icml2027}

\newpage
\appendix
\onecolumn
\section{Training details}
\label{sec:training_hyperparams}
Experts are trained for 400 steps with $G = 16$ responses for each of 64 prompts per step and
$\epsilon_{\max} = 4$ in Eq.~\eqref{eq:cispo}. Students are distilled with Eq.~\eqref{eq:opd} on 512 prompts per
step with one response each; empty and truncated responses are removed. Students are trained for up to 500 steps and evaluated at intermediate
checkpoints. Both models use Adam ($\beta_1=0.9$, $\beta_2=0.95$, no weight decay, gradient clipping at 1.0), 25
warmup steps followed by a constant learning rate, sampling at temperature 1.0 and a maximum sequence length of
65{,}536 tokens. 
\section{Detailed results for each finding}
\label{app:breakdown}

The main text analyses overall trends for OPD across model families and domains for different settings. In this section we provide breakdown for each finding split by student model
(\qwen and \nmc, 6 runs each) and by domains, using the same checkpoints and statistics. Note that the when we breakdown the tests lose significance owing to a much smaller sample size, as a result we report means. 

\subsection{Recovery, transfer and forgetting by model and evaluation}
\label{app:rq123}

\begin{figure*}[t]
  \centering
  \begin{subfigure}{\textwidth}
    \centering
    \includegraphics[width=\textwidth]{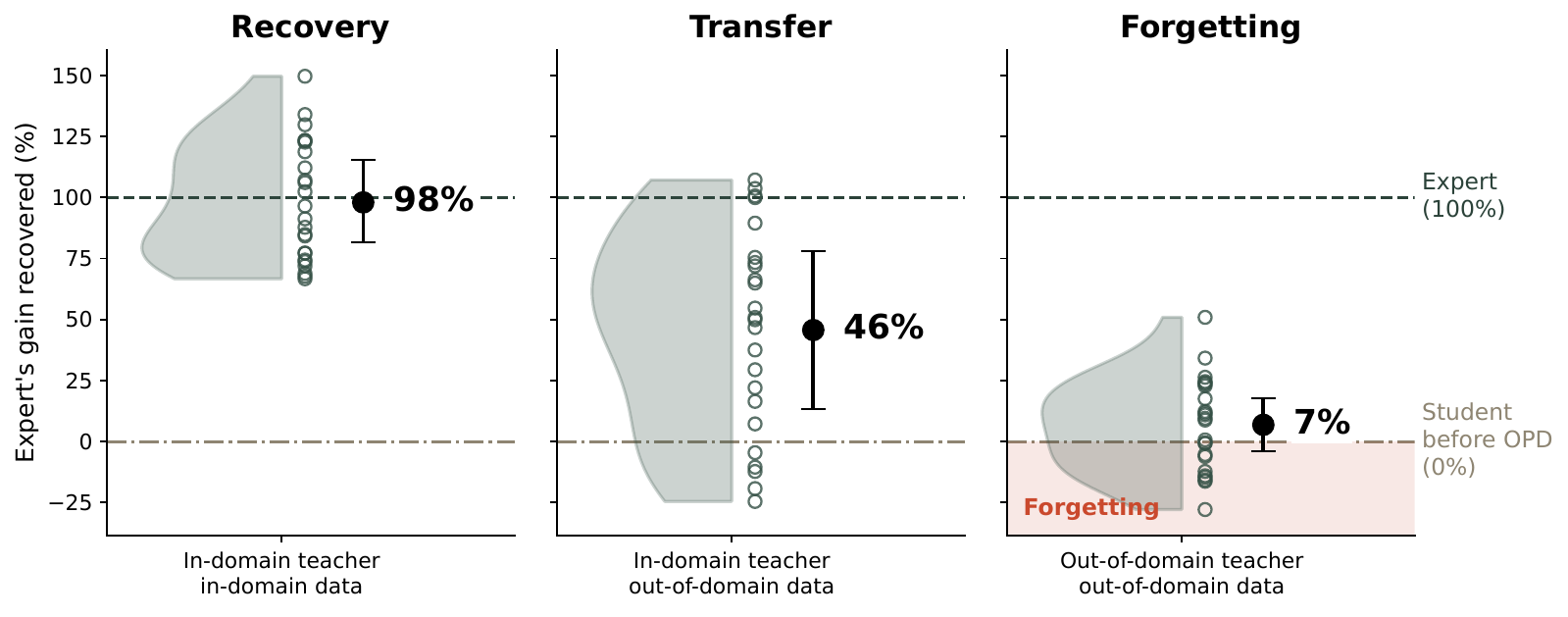}
    \caption{\qwen students (6 runs).}
    \label{fig:app_rq123_qwen}
  \end{subfigure}
  \par\medskip
  \begin{subfigure}{\textwidth}
    \centering
    \includegraphics[width=\textwidth]{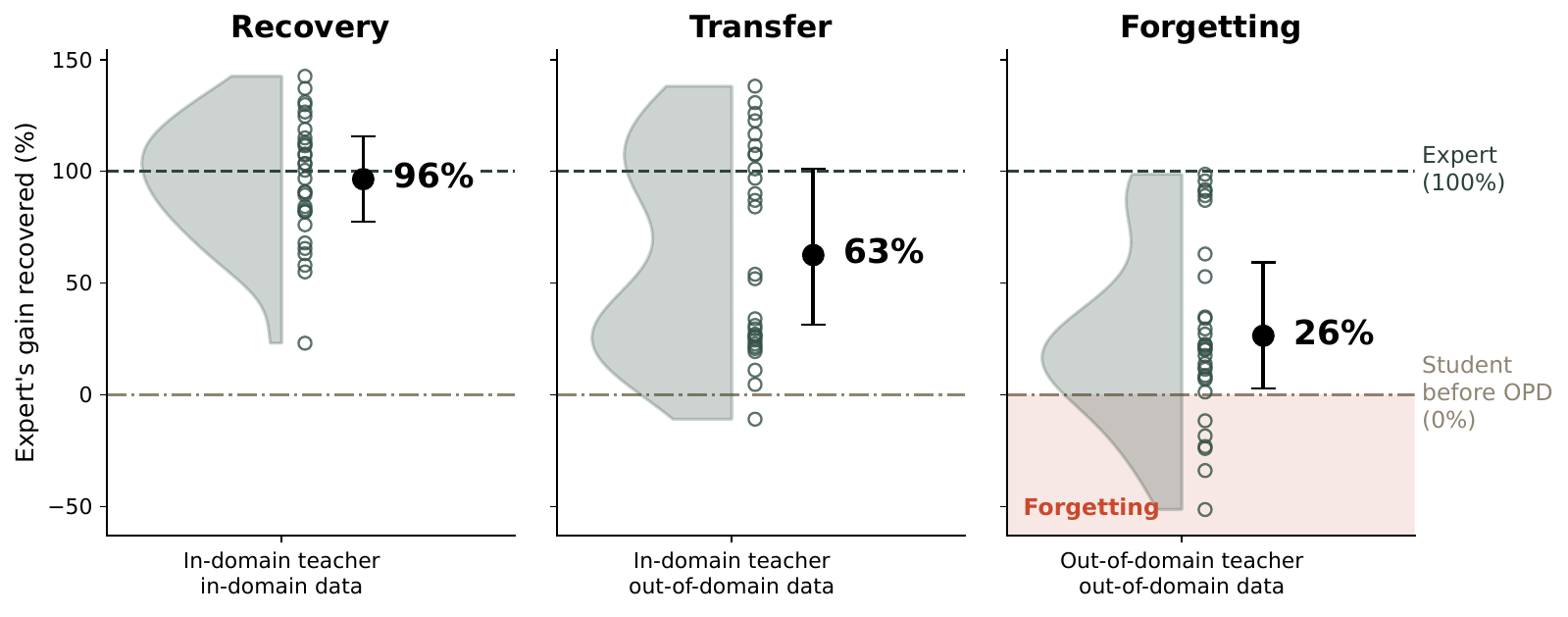}
    \caption{\nmc students (6 runs).}
    \label{fig:app_rq123_c5}
  \end{subfigure}
  \caption{\textbf{Recovery, transfer and forgetting by student model.}
    As \Cref{fig:rq123}, for each student model separately. Each circle is one student, task and checkpoint
    (step $\geq 100$); the half violin is a kernel density estimate, and the black point and label give the
    model's mean with a 95\% confidence interval from bootstrapping over its 6 runs. Y-axes differ between the
    two models. One-sided t-tests on per-run means, \qwen and \nmc: recovery above initialization $p<.001$
    and $p<.001$, below the experts $p=.42$ and $p=.44$; transfer above initialization $p=.025$ and $p=.010$,
    below the experts $p=.014$ and $p=.098$; forgetting below initialization $p=.84$ and $p=.93$, below the
    experts $p<.001$ and $p=.008$.}
  \label{fig:app_rq123_model}
\end{figure*}

\paragraph{By model.}
First, for both the model families, we show the three settings of \emph{recovery}, \emph{transfer} and \emph{forgetting} of the main text (\Cref{fig:app_rq123_model}). \emph{Recovery} is 98\%
(with 95\% CI being $[82, 115]$) for \qwen and 96\% ($[77, 116]$) for \nmc. Neither of them are significantly different from the experts
($p=.42$ and $p=.44$). \emph{Transfer} is 46\% ($[13, 78]$) and 63\% ($[31, 101]$), respectively. We find them both to be significantly above
initialization ($p=.025$ and $p=.010$), and \qwen is significantly below the experts ($p=.014$) while \nmc
is not ($p=.098$) suggesting partial \emph{transfer}. For the \emph{forgetting} setting, the gain is 7\% ($[-4, 18]$) and 26\% ($[3, 59]$) respectively and neither model is significantly below
initialization ($p=.84$ and $p=.93$), whereas both stay below the experts ($p<.001$ and $p=.008$).

\begin{figure*}[t]
  \centering
  \begin{subfigure}{\textwidth}
    \centering
    \includegraphics[width=\textwidth]{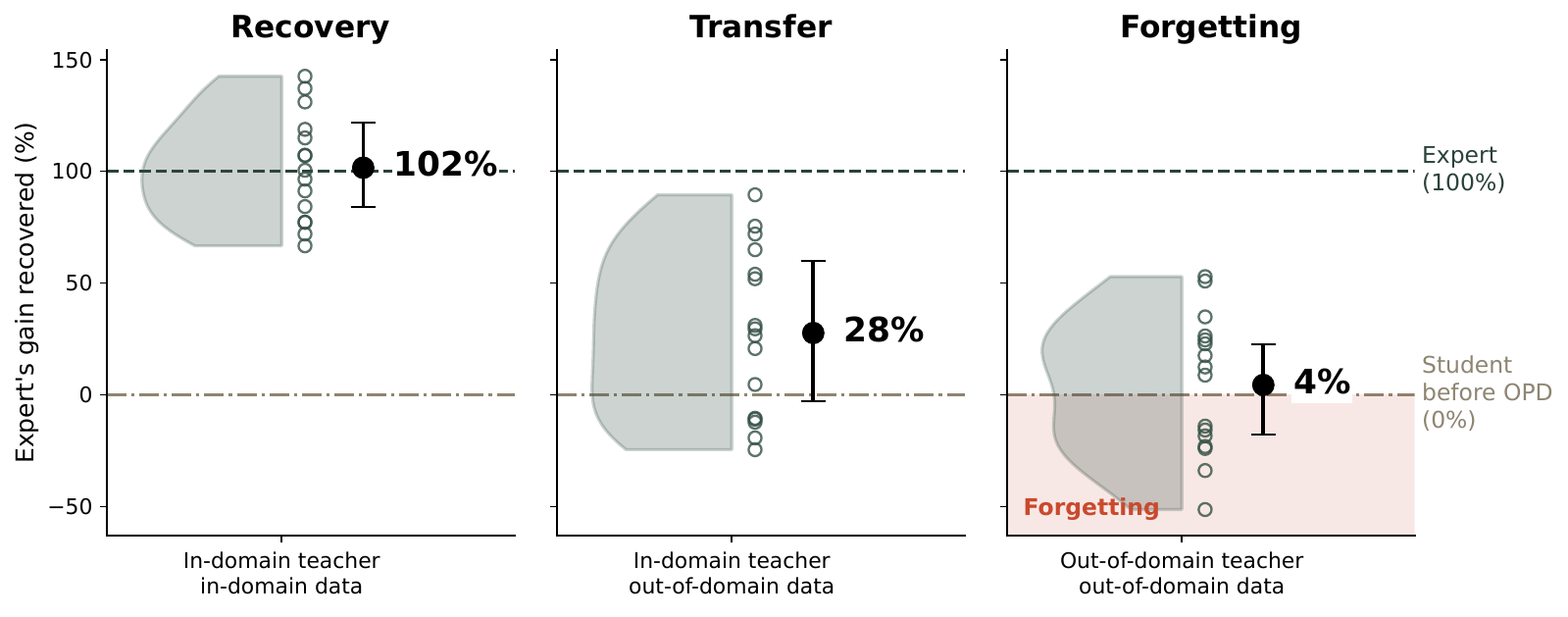}
    \caption{STEM (reasoning).}
    \label{fig:app_rq123_stem}
  \end{subfigure}
  \par\smallskip
  \begin{subfigure}{\textwidth}
    \centering
    \includegraphics[width=\textwidth]{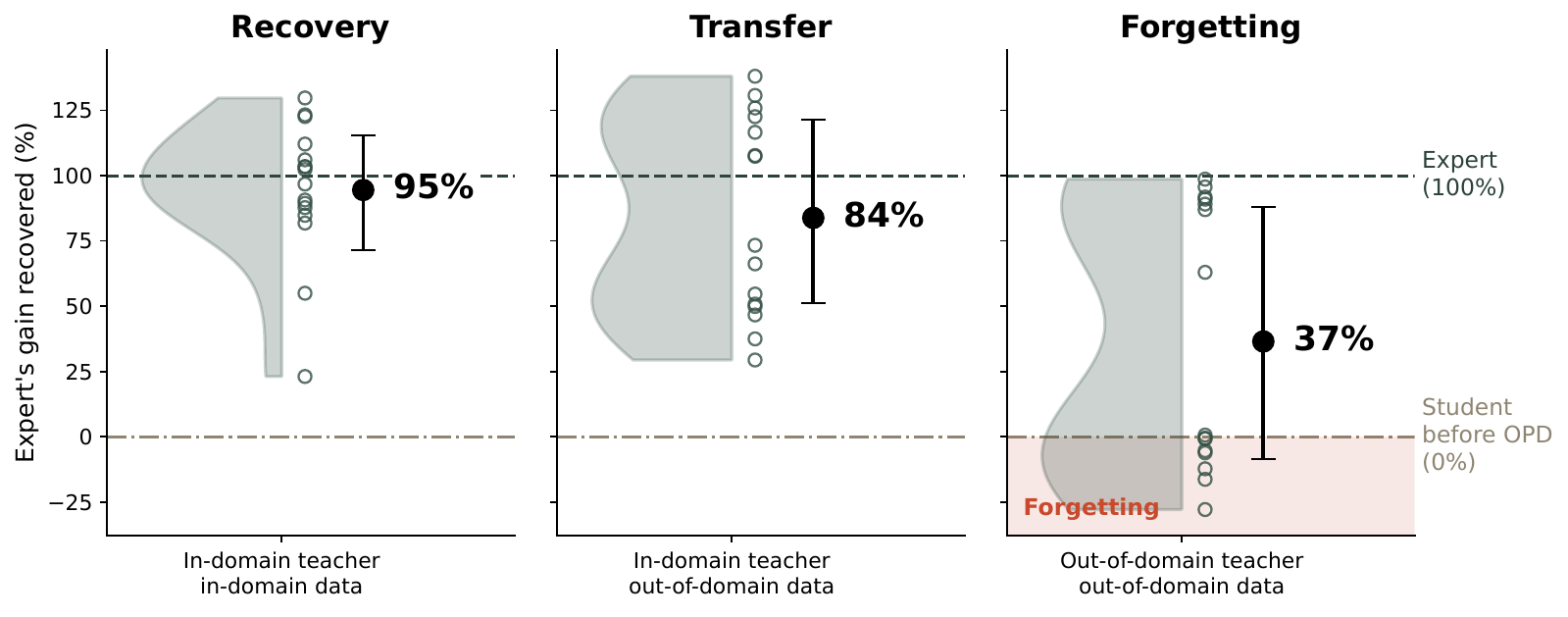}
    \caption{MT (WMT24).}
    \label{fig:app_rq123_mt}
  \end{subfigure}
  \caption{\textbf{Recovery, transfer and forgetting by evaluated domain: STEM and MT.}
    As \Cref{fig:rq123}, for each domain separately; \Cref{fig:app_rq123_domain_agentic} shows the agentic domain.
    STEM and MT pool \qwen and \nmc students (4 runs per setting). Each circle is one student, task and checkpoint
    (step $\geq 100$); the black point and label give the mean with a 95\% confidence interval from bootstrapping over
    runs. Y-axes differ between panels. One-sided t-tests on per-run means, STEM and MT: recovery above
    initialization $p=.001$ and $p=.002$, below the experts $p=.59$ and $p=.34$; transfer above initialization
    $p=.13$ and $p=.013$, below the experts $p=.017$ and $p=.29$; forgetting below initialization $p=.63$ and
    $p=.88$, below the experts $p=.002$ and $p=.059$.}
  \label{fig:app_rq123_domain}
\end{figure*}

\begin{figure*}[t]
  \centering
  \begin{subfigure}{\textwidth}
    \centering
    \includegraphics[width=\textwidth]{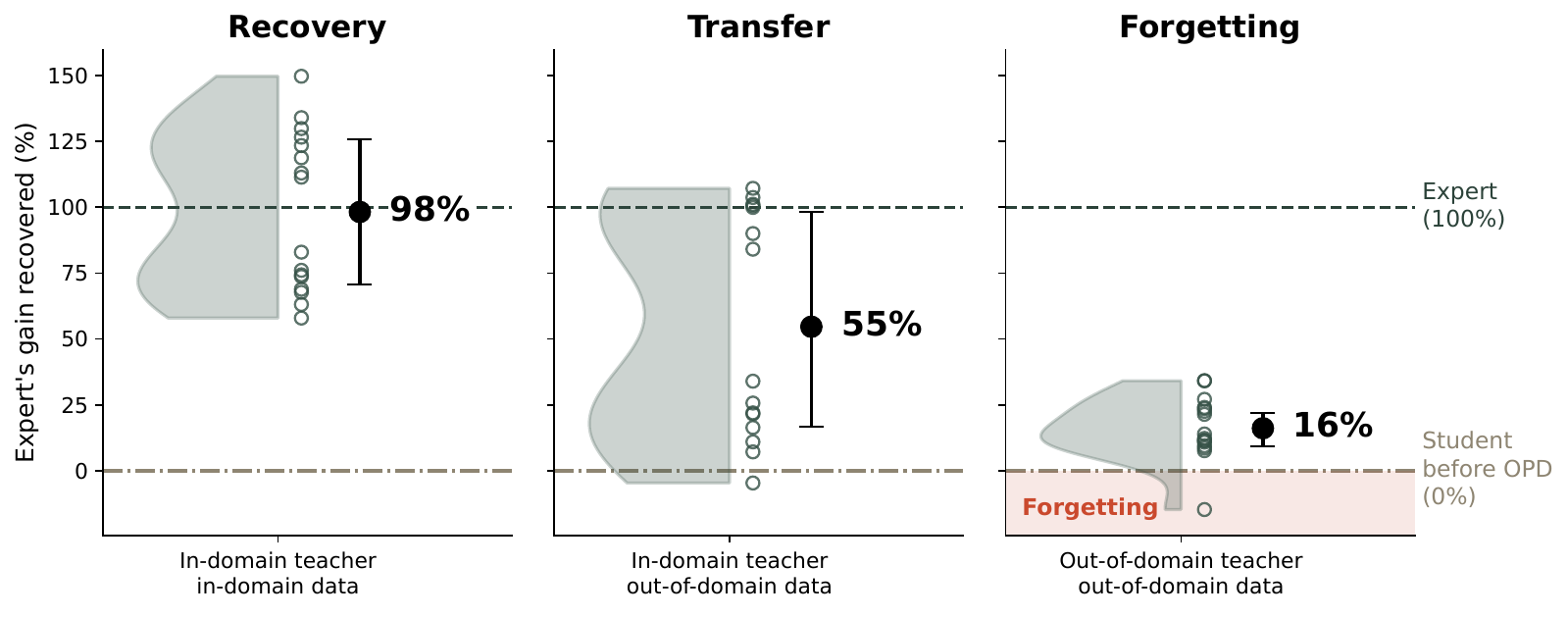}
    \caption{Agentic: EnterpriseOpsGym.}
    \label{fig:app_rq123_eog}
  \end{subfigure}
  \par\smallskip
  \begin{subfigure}{\textwidth}
    \centering
    \includegraphics[width=\textwidth]{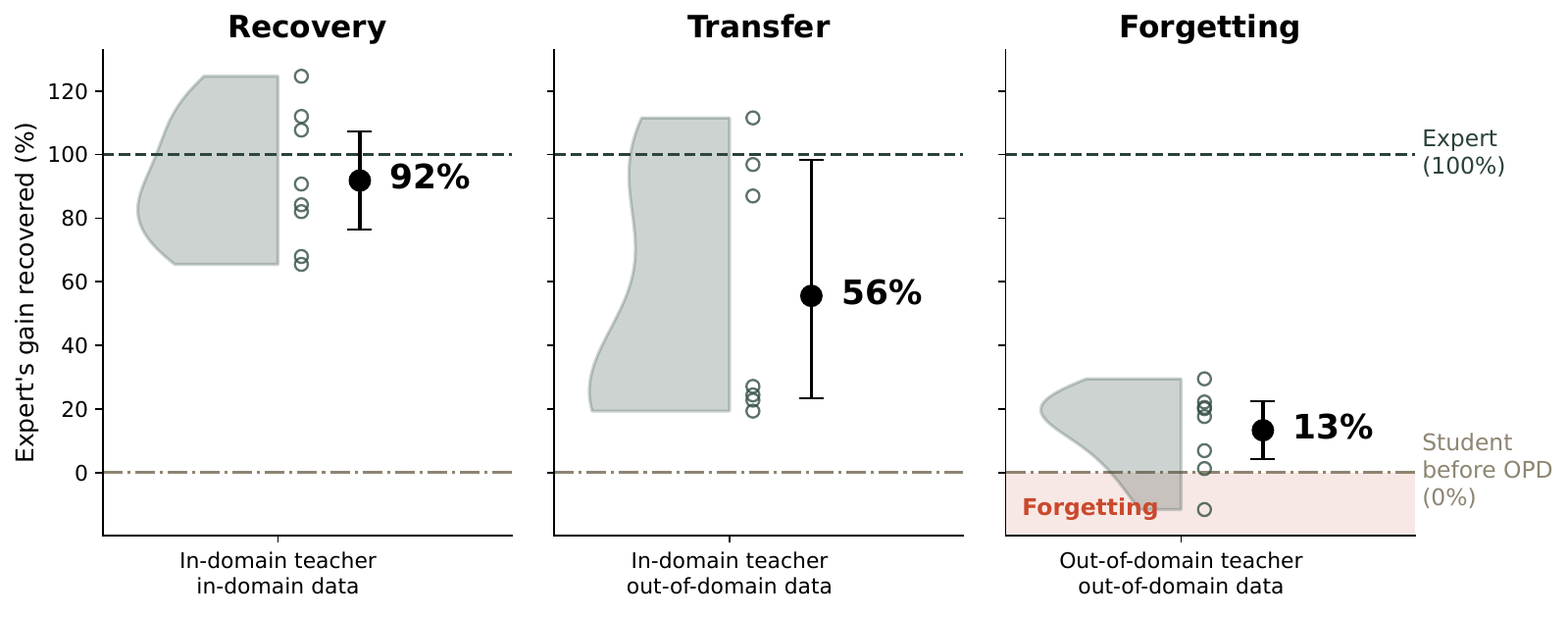}
    \caption{Agentic: AgentQA (\nmc only, 2 runs).}
    \label{fig:app_rq123_north}
  \end{subfigure}
  \caption{\textbf{Recovery, transfer and forgetting by evaluated domain: agentic.}
    As \Cref{fig:app_rq123_domain}, with the agentic domain split into its two evaluations. EnterpriseOpsGym pools
    \qwen and \nmc students (4 runs per setting); AgentQA is evaluated only for \nmc (2 runs per setting), so its
    intervals rest on two runs. EnterpriseOpsGym and AgentQA p-values are presented respectively: recovery above
    initialization $p=.004$ and $p=.053$, below the experts $p=.46$ and $p=.34$; transfer above initialization
    $p=.047$ and $p=.18$, below the experts $p=.082$ and $p=.24$; forgetting below initialization $p=.99$ and
    $p=.81$. While these p-values do not carry a lot of strengths, we nevertheless highlight them to show consistency with the main results in the paper.}
  \label{fig:app_rq123_domain_agentic}
\end{figure*}

\paragraph{By domain.}
For each evaluations, we pool both the models to breakdown the three settings (\Cref{fig:app_rq123_domain,fig:app_rq123_domain_agentic}).  \emph{Recovery} is 102\% for STEM, 95\% for MT and 96\% for agentic, and for none of them the students are significantly below the experts
($p \geq .34$). For the \emph{transfer} settings, students evaluated for MT are above initialization with 84\% gain with $p=0.013$ and 55\% with $p=0.047$ for transfer on agentic domains and 28\% transfer on STEM domain with $p=.13$. For no domain we see significant \emph{forgetting} ($p \geq .63$ for being below initialization). However, note that with only four runs per cell, these tests
carry little power. Within the agentic domain the two evaluations agree. EnterpriseOpsGym recovers 98\%, transfers
55\% (above initialization, $p=.047$) and sits at 16\% outside the teacher's expertise (above initialization,
$p=.010$). AgentQA, evaluated only for \nmc on two runs, recovers 92\%, transfers 56\% and sits at 13\% for the forgetting setting. With two
runs none of these differ significantly from initialization or the experts.

\begin{figure*}[t]
  \centering
  \includegraphics[width=\textwidth]{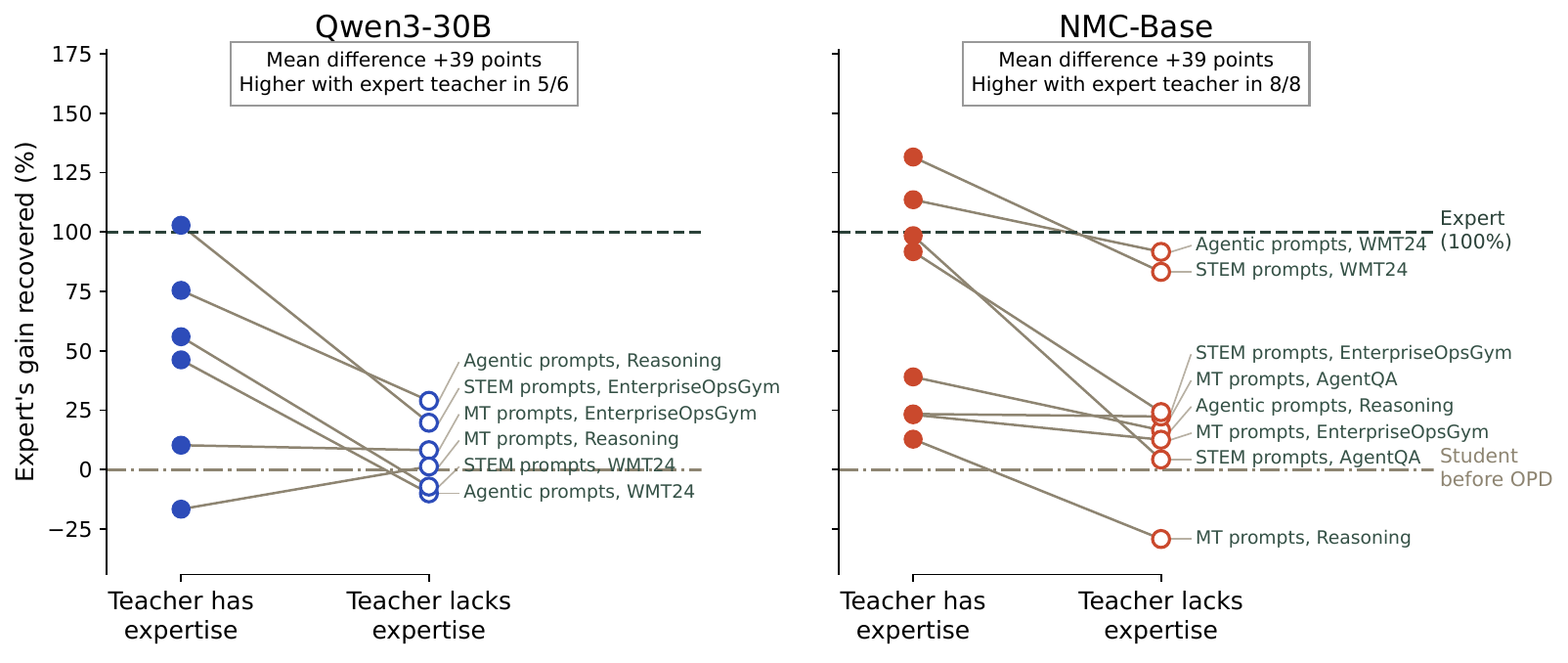}
  \caption{\textbf{Transfer with and without the evaluated expertise in the teacher, on the same prompts.}
    Each line is one matched pair between students that only differ in whether their teacher has (bold circle) or lacks (hollow circle) the expertise they are being evaluated on for \emph{transfer}. Values are the share of the experts' gain recovered, averaged over checkpoints (step $\geq 100$).
    The box gives the mean difference and the number of pairs where the student of the teacher with the evaluated expertise is higher. 
    Generally, we observe the teachers that contain expertise to transfer significantly more than teachers that lack expertise.}
  \label{fig:app_matched_control}
\end{figure*}

\paragraph{Does \emph{transfer} come from the teacher's expertise?}
A student evaluated outside its distillation prompts could improve because the teacher holds that expertise, or
simply because distillation on any prompts helps. Each student evaluated for \emph{transfer} has a matched control which is distilled on the same prompts and evaluated on the same task, but from the other teacher that is expert on
those prompts (treatment) and lacks the evaluated expertise (control), as shown in \Cref{fig:app_matched_control}. The teacher with the
expertise transfers more in 13 of the 14 pairs. On average it recovers 46\% against 7\% for \qwen
($+39$ points, paired $t$-test $p=.029$, 5 of 6 pairs) and 67\% against 28\% for \nmc ($+39$ points, $p=.005$, 8 of 8
pairs). The one exception is \qwen on reasoning from MT prompts, where neither teacher transfers. \emph{Transfer} is therefore carried by the teacher's expertise, not by the distillation prompts alone.

\begin{figure}[t]
  \centering
  \includegraphics[width=0.6\textwidth]{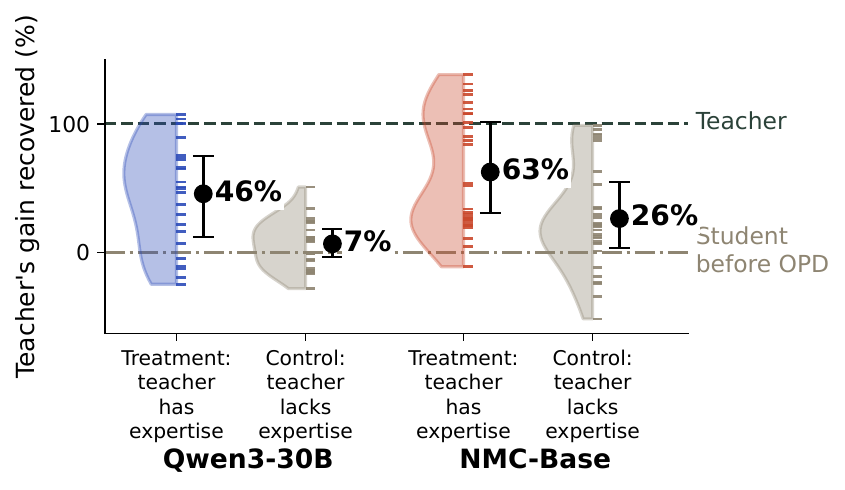}
  \caption{\textbf{Transfer and forgetting within the same runs.}
    Students evaluated outside their distillation prompts, on a task their teacher is expert in (treatment, the
    transfer setting) or not (control, the forgetting setting). Above initialization
    (one-sided): \qwen treatment $p=.025$, control $p=.16$; \nmc treatment $p=.010$, control $p=.074$. Treatment
    above control within runs: $p=.045$ (\qwen), $p=.011$ (\nmc). Overall, the teachers transfer more for the domains they possess their expertise in, than otherwise. Both treatment and control are trained on the same distillation prompts.}
  \label{fig:app_control}
\end{figure}

\Cref{fig:app_control} makes the complementary comparison where we compare each student on two
domains outside its distillation prompts: one where its teacher has expertise in i.e. \emph{transfer} and one where its teacher does not i.e \emph{forgetting}.
In other words, the teacher and the distillation prompts are fixed, and only the evaluated task changes. 
 After subtracting mean performance on both of the domains to rule out task difficulty, the gap within a run between the two evaluations for treatment vs control is $+39$ points for \qwen ($p=.045$, larger in
4 of 6 runs) and $+37$ points for \nmc ($p=.011$, 6 of 6 runs). 
We can safely say that a student, trained on the same prompts, gains
more on other domains that its teacher holds expertise in.

\begin{figure*}[t]
  \centering
  \includegraphics[width=0.5\textwidth]{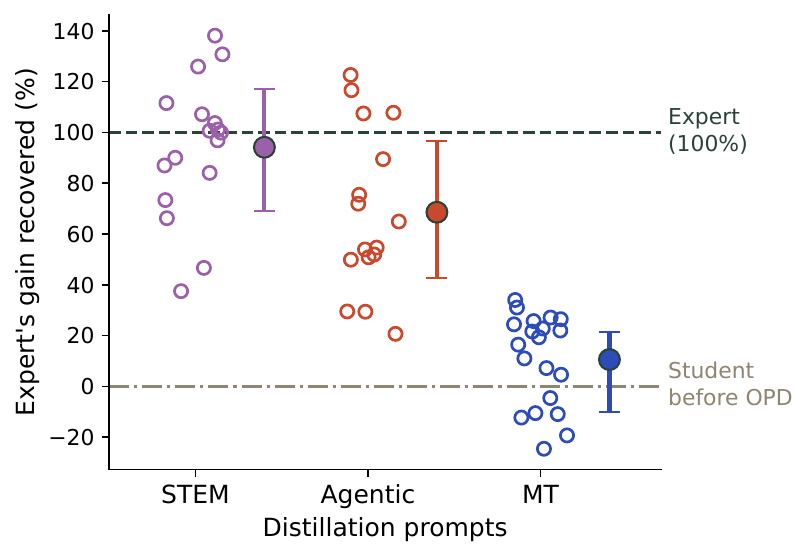}
  \caption{\textbf{Transfer by the domain of the distillation prompts.}
    \emph{Transfer} for each student model, split by the domain of the prompts it was distilled on.}
  \label{fig:app_transfer_data}
\end{figure*}

\paragraph{Why is \emph{transfer} bimodal?}
We observe \emph{transfer} to be bimodal in both models (\Cref{fig:app_rq123_model}), and we find the two modes are set by the domain of
the distillation prompts (\Cref{fig:app_transfer_data}). Specifically, we find that students distilled on MT prompts \emph{transfer} less (11\% on average) to the other two domains of STEM and Agentic, while students distilled on STEM or agentic
prompts \emph{transfer} more (over 68\%). Intuitively this makes sense as MT as a domain is much different than STEM and Agentic which are closer domains.

\begin{figure*}[t]
  \centering
  \begin{subfigure}{\textwidth}
    \centering
    \includegraphics[width=\textwidth]{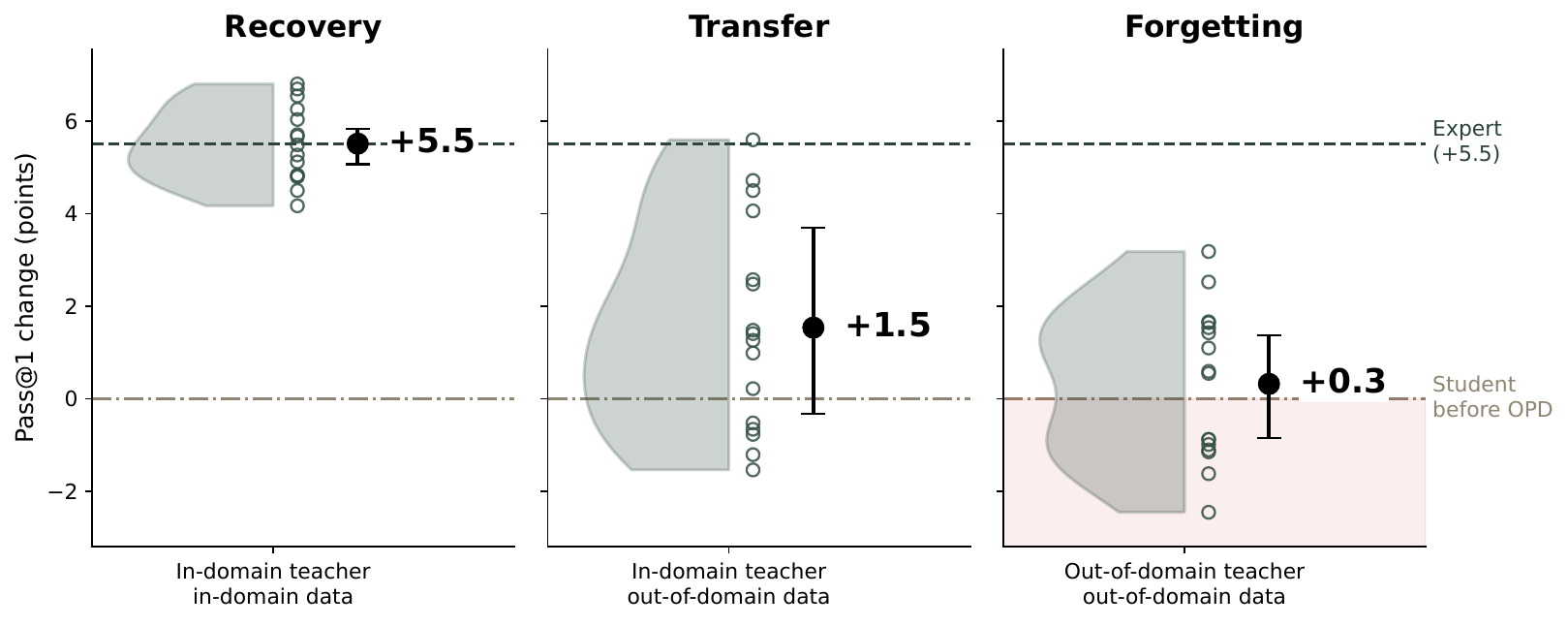}
    \caption{STEM (reasoning).}
    \label{fig:app_rq123_abs_stem}
  \end{subfigure}
  \par\smallskip
  \begin{subfigure}{\textwidth}
    \centering
    \includegraphics[width=\textwidth]{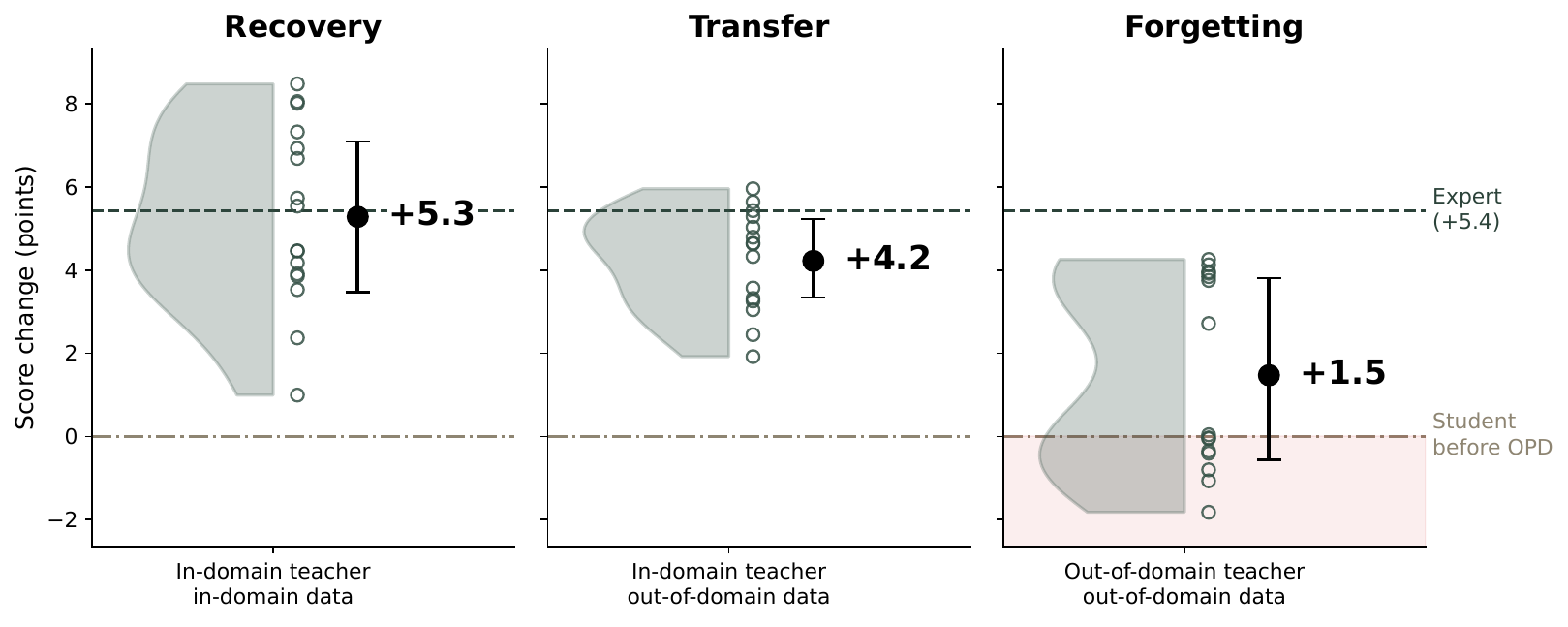}
    \caption{MT (WMT24).}
    \label{fig:app_rq123_abs_mt}
  \end{subfigure}
  \caption{\textbf{Recovery, transfer and forgetting in absolute points: STEM and MT.} As
    \Cref{fig:app_rq123_domain}, with the change from initialization in points instead of the share of the experts'
    gain. For STEM and MT respectively: recovery above initialization is $p<.001$ and $p=.010$, below the
    experts $p=.51$ and $p=.42$; transfer above initialization $p=.15$ and $p=.003$, below the experts $p=.024$ and
    $p=.22$; forgetting below initialization $p=.67$ and $p=.86$, below the experts $p=.001$ and $p=.069$. Note that with four runs per cell these tests have little power, so the figures show trends rather than strong evidence which fall in line with \cref{fig:rq123}.}
  \label{fig:app_rq123_abs_domain}
\end{figure*}

\begin{figure*}[t]
  \centering
  \begin{subfigure}{\textwidth}
    \centering
    \includegraphics[width=\textwidth]{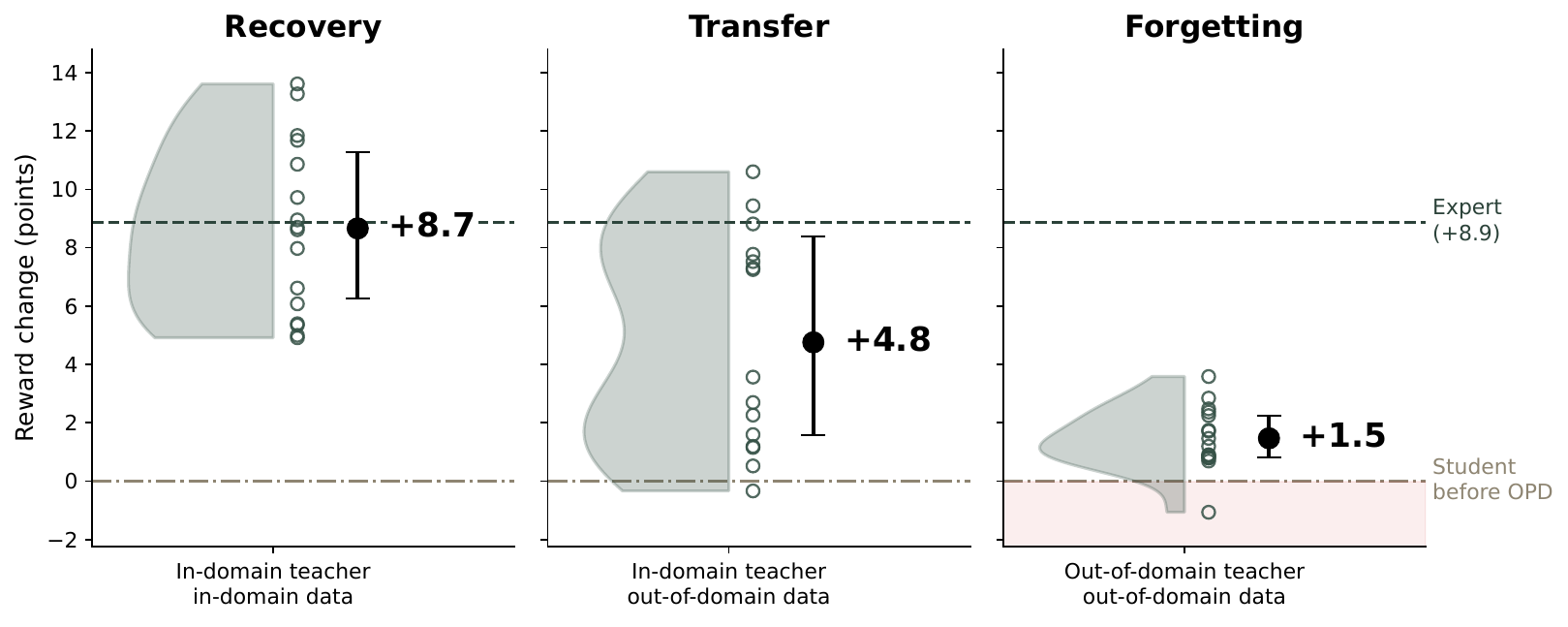}
    \caption{Agentic: EnterpriseOpsGym.}
    \label{fig:app_rq123_abs_eog}
  \end{subfigure}
  \par\smallskip
  \begin{subfigure}{\textwidth}
    \centering
    \includegraphics[width=\textwidth]{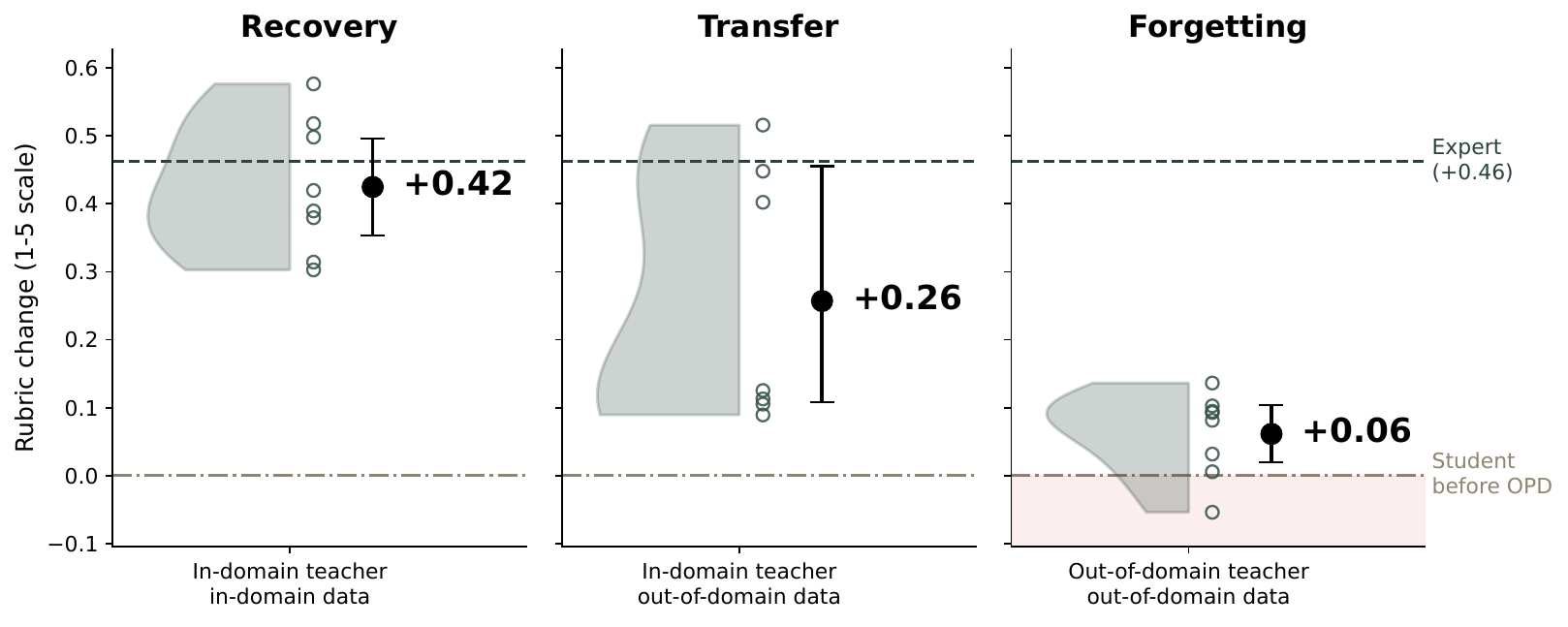}
    \caption{Agentic: AgentQA (\nmc only, 2 runs), on the 1--5 rubric.}
    \label{fig:app_rq123_abs_north}
  \end{subfigure}
  \caption{\textbf{Recovery, transfer and forgetting in absolute points: agentic.} As
    \Cref{fig:app_rq123_abs_domain}. EnterpriseOpsGym and AgentQA: recovery above initialization $p=.006$ and
    $p=.053$, below the experts $p=.45$ and $p=.34$; transfer above initialization $p=.047$ and $p=.18$, below the
    experts $p=.080$ and $p=.24$; forgetting below initialization $p=.98$ and $p=.81$, below the experts $p=.001$
    and $p=.033$.}
  \label{fig:app_rq123_abs_agentic}
\end{figure*}

\paragraph{Absolute numbers across all domains.}
Normalizing by gain percentage allows us to juxtapose all the evaluation benchmarks to observe the trends throughout the paper. 
\Cref{fig:app_rq123_abs_domain,fig:app_rq123_abs_agentic} show the same students in absolute units across the 3 settings for all the evaluation benchmarks.

\begin{figure}[t]
  \centering
  \includegraphics[width=0.5\textwidth]{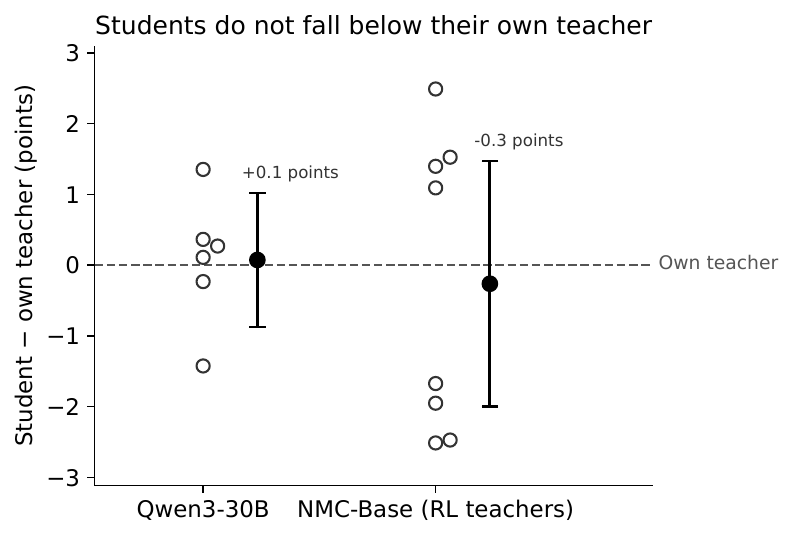}
  \caption{\textbf{Outside the teacher's expertise, students do not fall below their own teacher.}
    Student score minus the score of the teacher it was distilled from, in raw point (\qwen: 6 pairs; \nmc: 8 pairs, as AgentQA is only run for \nmc). Each run is evaluated for forgetting at its best in-domain checkpoint
    (step $\geq 100$), so the checkpoint
    is chosen fairly without looking at the plotted score.
    Black points are means with 95\% t-based confidence intervals. Overall, the students match the teachers for the domain outside the teachers' expertise as well as distillation data.}
  \label{fig:app_own_teacher}
\end{figure}

\subsection{Scaling OPD training by model and evaluation}
\label{app:rq4}

\begin{figure*}[t]
  \centering
  \begin{subfigure}{0.32\textwidth}
    \centering
    \includegraphics[width=\linewidth]{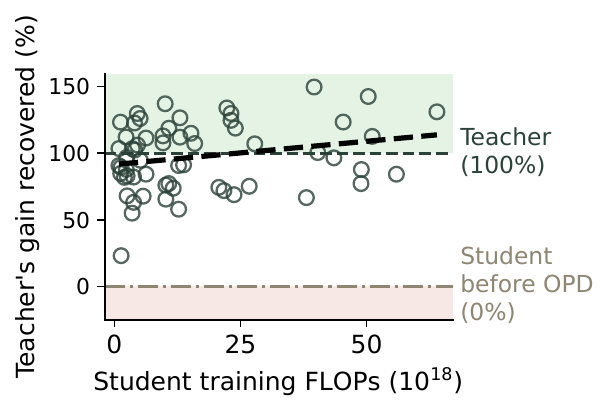}
    \caption{Recovery.}
  \end{subfigure}\hfill
  \begin{subfigure}{0.32\textwidth}
    \centering
    \includegraphics[width=\linewidth]{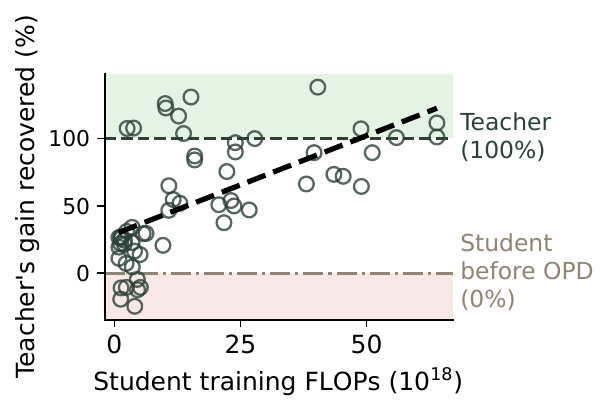}
    \caption{Transfer.}
  \end{subfigure}\hfill
  \begin{subfigure}{0.32\textwidth}
    \centering
    \includegraphics[width=\linewidth]{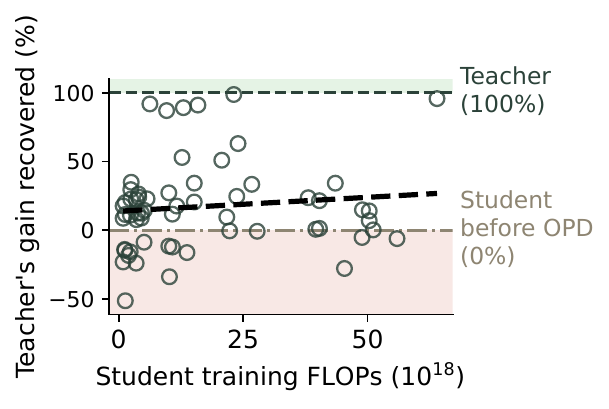}
    \caption{Forgetting.}
  \end{subfigure}
  \caption{\textbf{Recovery, transfer and forgetting against student training compute.}
    As \Cref{fig:rq4_tokens}, with the x-axis in student training FLOPs. Each circle is one student, task and checkpoint
    (step $\geq 100$; both models, 12 runs). The dashed line is a least-squares fit; Pearson $r=0.23$, $p=.075$
    (recovery), $r=0.59$, $p<.001$ (transfer) and $r=0.11$, $p=.41$ (forgetting). Overall the trends are same as in the main text where recovery and forgetting are flat whereas transfer scales.}
  \label{fig:app_flops}
\end{figure*}

\paragraph{Against training compute.}
In \Cref{fig:app_flops} we replace distillation tokens with the student's training compute, estimated as
$6 N D$ floating-point operations (FLOPs) for $N$ active parameters and $D$ distillation tokens ($N=3.3$B for \qwen and about
3B for \nmc) to confirm the same trends we saw in \cref{sec:finding_scaling}.

\begin{figure*}[t]
  \centering
  \begin{subfigure}{0.32\textwidth}
    \centering
    \includegraphics[width=\linewidth]{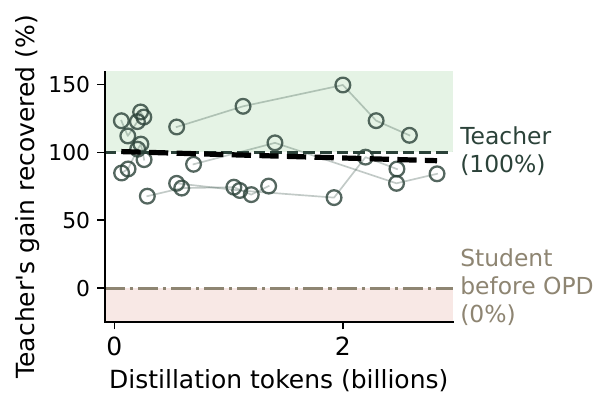}
    \caption{\qwen, recovery.}
  \end{subfigure}\hfill
  \begin{subfigure}{0.32\textwidth}
    \centering
    \includegraphics[width=\linewidth]{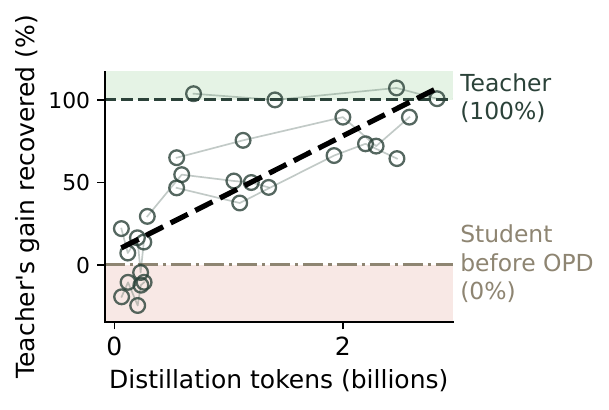}
    \caption{\qwen, transfer.}
  \end{subfigure}\hfill
  \begin{subfigure}{0.32\textwidth}
    \centering
    \includegraphics[width=\linewidth]{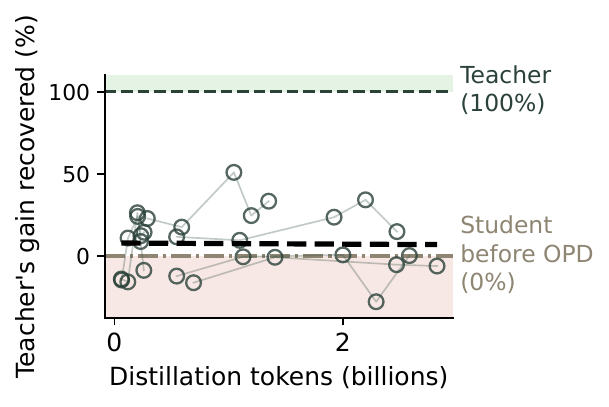}
    \caption{\qwen, forgetting.}
  \end{subfigure}
  \par\medskip
  \begin{subfigure}{0.32\textwidth}
    \centering
    \includegraphics[width=\linewidth]{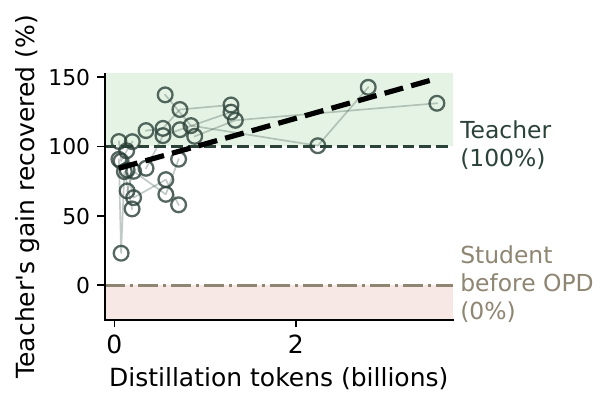}
    \caption{\nmc, recovery.}
  \end{subfigure}\hfill
  \begin{subfigure}{0.32\textwidth}
    \centering
    \includegraphics[width=\linewidth]{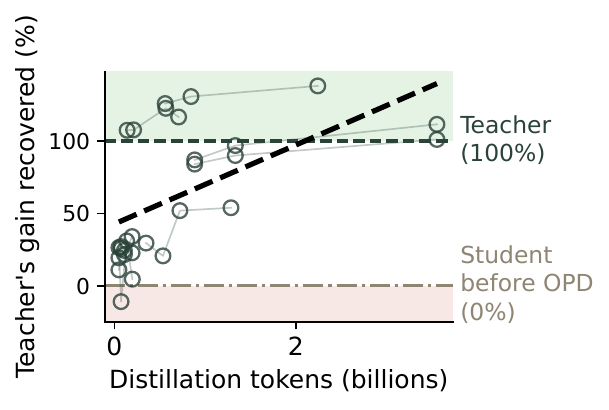}
    \caption{\nmc, transfer.}
  \end{subfigure}\hfill
  \begin{subfigure}{0.32\textwidth}
    \centering
    \includegraphics[width=\linewidth]{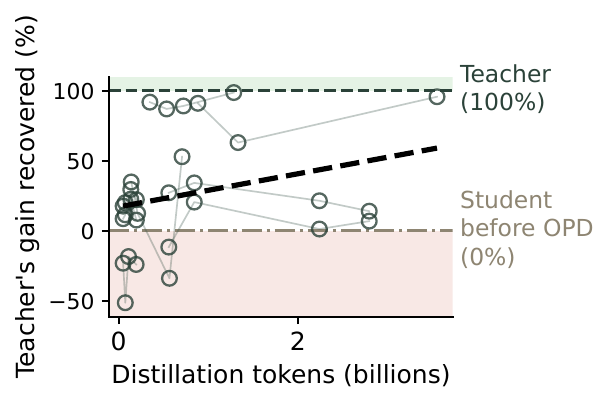}
    \caption{\nmc, forgetting.}
  \end{subfigure}
  \caption{\textbf{Recovery, transfer and forgetting against distillation tokens, by student model.}
    As \Cref{fig:rq4_tokens}, for each student model separately (6 runs
    each). Each circle is one student, task and checkpoint (step $\geq 100$), and thin lines join the checkpoints of
    one run and task. Green: student above the experts; red: student below initialization. The dashed line is a
    least-squares fit; Pearson r and p for \qwen and \nmc respectively are: \emph{recovery} $r=-0.10$, $p=.62$ and $r=0.55$, $p=.001$;
    \emph{transfer} $r=0.79$, $p<.001$ and $r=0.56$, $p=.002$; \emph{forgetting} $r=-0.02$, $p=.93$ and $r=0.28$, $p=.13$.}
  \label{fig:app_tokens_model}
\end{figure*}

\paragraph{By model.}
\Cref{fig:app_tokens_model} breaks down \Cref{fig:rq4_tokens} for each
student model. For \emph{recovery} we see no trend for \qwen ($r=-0.10$, $p=.62$) and a positive one for \nmc
($r=0.55$, $p=.001$). For \emph{transfer} we see consistent growth with tokens in both \qwen and \nmc with $r=0.79$, $p<.001$ and $r=0.56$, $p=.002$, respectively and \emph{forgetting} shows
no trend  $r=-0.02$, $p=.93$ and $r=0.28$, $p=.13$, which is consistent with the results in the main paper \cref{sec:finding_scaling}.

\begin{figure*}[t]
  \centering
  \begin{subfigure}{0.32\textwidth}
    \centering
    \includegraphics[width=\linewidth]{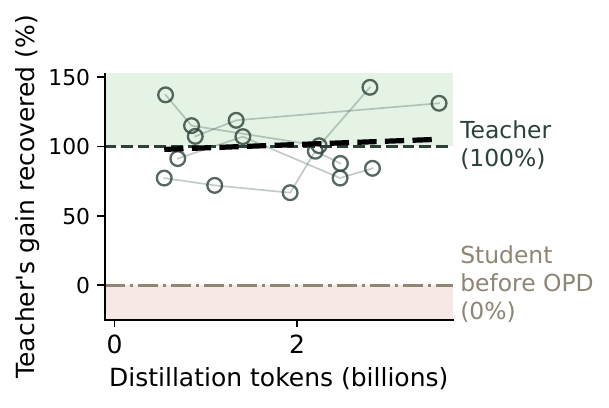}
    \caption{STEM, recovery.}
  \end{subfigure}\hfill
  \begin{subfigure}{0.32\textwidth}
    \centering
    \includegraphics[width=\linewidth]{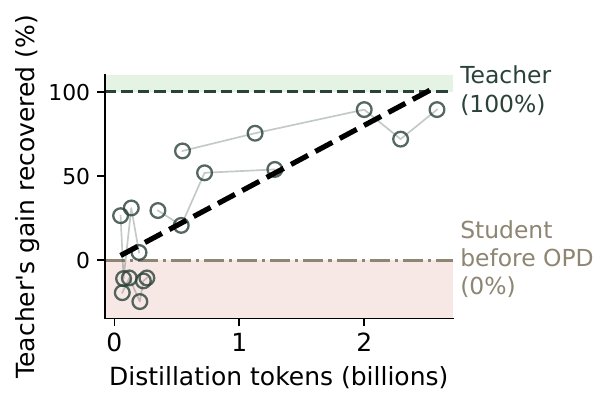}
    \caption{STEM, transfer.}
  \end{subfigure}\hfill
  \begin{subfigure}{0.32\textwidth}
    \centering
    \includegraphics[width=\linewidth]{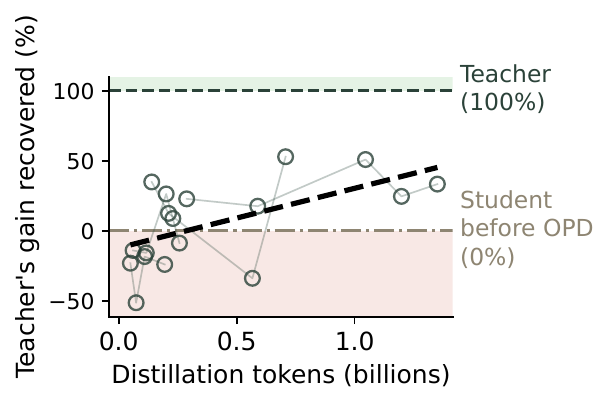}
    \caption{STEM, forgetting.}
  \end{subfigure}
  \par\medskip
  \begin{subfigure}{0.32\textwidth}
    \centering
    \includegraphics[width=\linewidth]{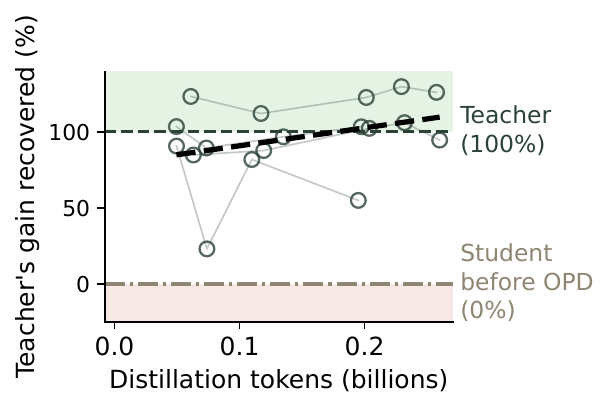}
    \caption{MT, recovery.}
  \end{subfigure}\hfill
  \begin{subfigure}{0.32\textwidth}
    \centering
    \includegraphics[width=\linewidth]{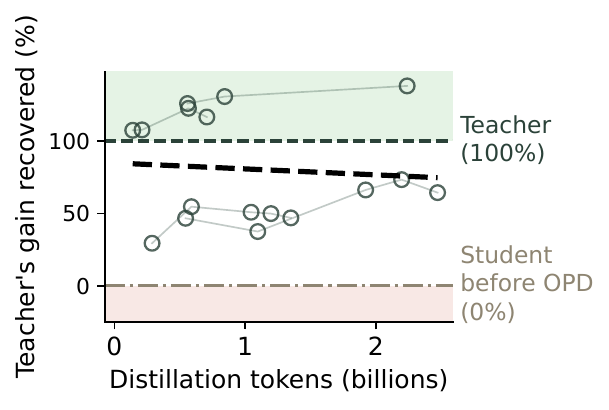}
    \caption{MT, transfer.}
  \end{subfigure}\hfill
  \begin{subfigure}{0.32\textwidth}
    \centering
    \includegraphics[width=\linewidth]{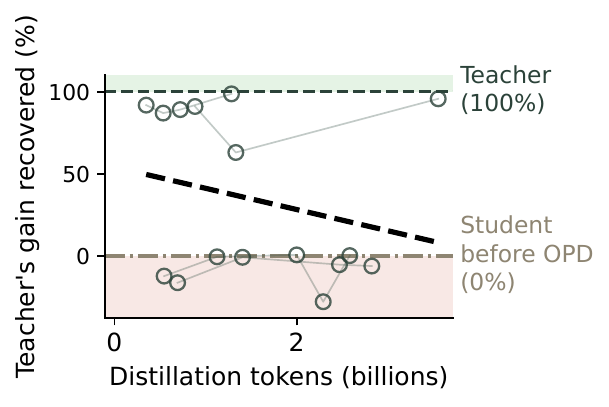}
    \caption{MT, forgetting.}
  \end{subfigure}
  \par\medskip
  \begin{subfigure}{0.32\textwidth}
    \centering
    \includegraphics[width=\linewidth]{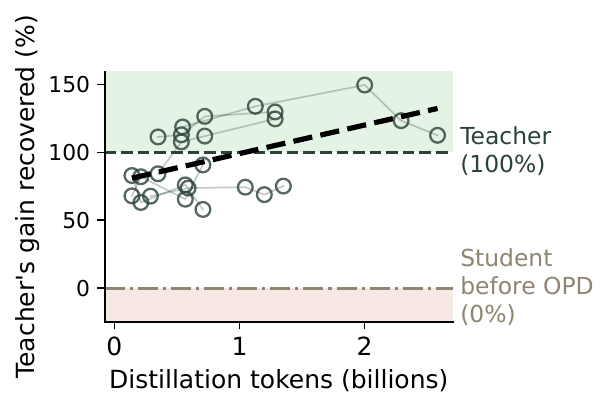}
    \caption{Agentic, recovery.}
  \end{subfigure}\hfill
  \begin{subfigure}{0.32\textwidth}
    \centering
    \includegraphics[width=\linewidth]{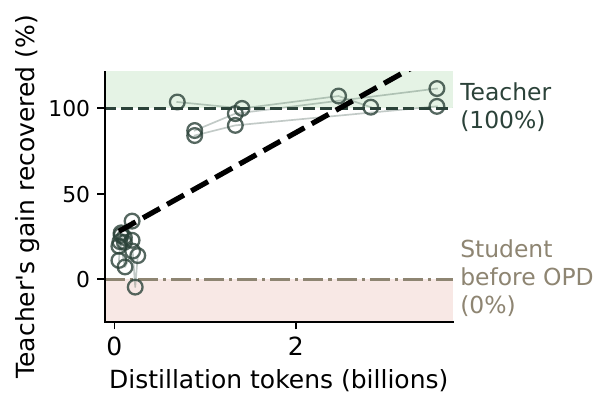}
    \caption{Agentic, transfer.}
  \end{subfigure}\hfill
  \begin{subfigure}{0.32\textwidth}
    \centering
    \includegraphics[width=\linewidth]{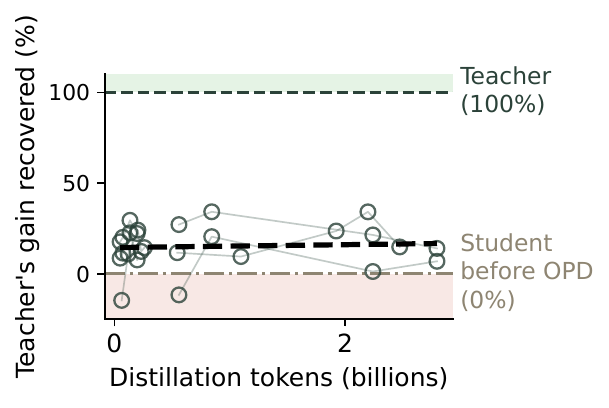}
    \caption{Agentic, forgetting.}
  \end{subfigure}
  \caption{\textbf{Recovery, transfer and forgetting against distillation tokens, by evaluated domain.}
    As \Cref{fig:rq4_tokens}, for the tasks of each domain separately
    (both student models, 4 runs per domain and setting). Pearson r and p,
    STEM, MT and agentic for \emph{recovery} $r=0.10$, $p=.72$, $r=0.34$, $p=.16$ and $r=0.51$, $p=.008$, respectively; transfer
    $r=0.82$, $p<.001$, $r=-0.08$, $p=.75$ and $r=0.82$, $p<.001$; forgetting $r=0.58$, $p=.011$, $r=-0.25$,
    $p=.35$ and $r=0.07$, $p=.75$. For transfer on MT, despite the overall trend suggesting decline, \cref{tab:app_token_doubling} confirms within-run rate to be positive and significant.}
  \label{fig:app_tokens_domain}
\end{figure*}

\paragraph{By domain.}
\Cref{fig:app_tokens_domain} splits the three settings by the domain of the evaluated task. \emph{Recovery} has no
significant trend for STEM ($r=0.10$, $p=.72$) or MT ($r=0.34$, $p=.16$) and rises for agentic ($r=0.51$, $p=.008$).
\emph{Transfer} rises with tokens for STEM ($r=0.82$, $p<.001$) and agentic ($r=0.82$, $p<.001$); for MT the pooled trend is
flat ($r=-0.08$, $p=.75$), but every MT run improves within itself ($+8.0\%$ per doubling, $p=.016$, 4 of 4 runs up). Finally, no domain \emph{forgets}: gain for the \emph{forgetting} setting rises for STEM ($r=0.58$, $p=.011$) and is flat for MT ($r=-0.25$, $p=.35$) and agentic
($r=0.07$, $p=.75$). Within runs all three slopes are positive ($+4.4\%$, $+3.8\%$ and $+5.5\%$ per doubling,
$p \geq .056$). Note that with four runs per domain however, these tests have little power. As a result, we look into overall trends for within-run gains across the three settings in \cref{tab:app_token_doubling}.

\begin{figure}[t]
  \centering
  \includegraphics[width=0.5\textwidth]{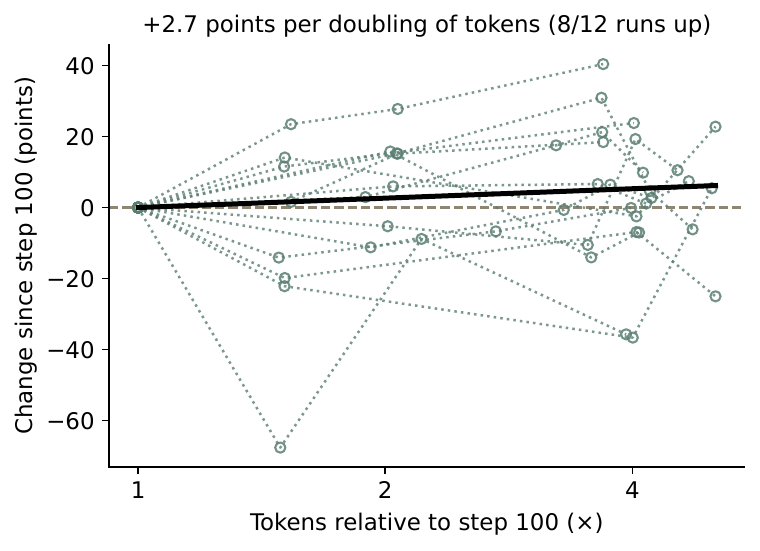}
  \caption{\textbf{\emph{Recovery} does not drop within a run as distillation continues.}
    \emph{Recovery} relative to the same run's step-100 checkpoint, against the token
    ratio. Light-green dotted lines track within run gains and the black bold line tracks overall trend across checkpoints. Overall, we find as we double the tokens, \emph{recovery} does not suffer.}
  \label{fig:app_in_domain_within_run}
\end{figure}

\paragraph{Within-run trends for \emph{recovery}, \emph{transfer} and \emph{forgetting}.} \cref{tab:app_token_doubling} provides within-run trends for \emph{recovery}, \emph{transfer} and \emph{forgetting} for as we scale training. This is complementary to across run trends which confirm that \emph{transfer} indeed scales with training and \emph{recovery} and \emph{forgetting} do not suffer. \crefrange{fig:app_in_domain_within_run}{fig:rq5_outside_expertise} plot within-run gains as we scale training to represent the results in \cref{tab:app_token_doubling}.

\begin{table*}[t]
  \centering
  \caption{\textbf{Within-run change per doubling of distillation tokens.} For each run, we fit a line through its checkpoints from step 100 onwards against $log_2$ of the tokens seen. Each cell gives the average change per doubling of tokens in percentage points of the experts' gain, then in brackets the p-value and how many runs went up. We only provide p-values for aggregate trends as for small sample sizes they don't make sense. Overall we find \emph{recovery} to be flat, and gain for \emph{transfer} and \emph{forgetting} setting to be significantly increasing with doubling of tokens.}
  \label{tab:app_token_doubling}
  \small
  \setlength{\tabcolsep}{4pt}
  \begin{tabular}{lcccccc}
    \toprule
    & \textbf{All} & \multicolumn{2}{c}{\textbf{By student model}} & \multicolumn{3}{c}{\textbf{By evaluated domain}} \\
    \cmidrule(lr){3-4} \cmidrule(lr){5-7}
    \textbf{Setting} & (12 runs) & \qwen\ (6) & \nmc\ (6) & STEM (4) & MT (4) & Agentic (4) \\
    \midrule
    Recovery   & $+2.7$ ($p=0.21$, 8/12)  & $+2.4$ (5/6) & $+3.0$ (3/6) & $+1.9$ (2/4) & $+1.5$ (3/4) & $+4.6$ (3/4) \\
    Transfer   & $+5.6$ ($p=0.010$, 10/12) & $+4.1$ (5/6) & $+7.0$ (5/6) & $+6.3$ (3/4) & $+8.0$ (4/4) & $+2.4$ (3/4) \\
    Forgetting & $+4.6$ ($p=0.013$, 10/12) & $+7.4$ (6/6) & $+1.8$ (4/6) & $+4.4$ (3/4) & $+3.8$ (4/4) & $+5.5$ (3/4) \\
    \bottomrule
  \end{tabular}
\end{table*}

\begin{figure*}[t]
  \centering
  \includegraphics[width=0.5\textwidth]{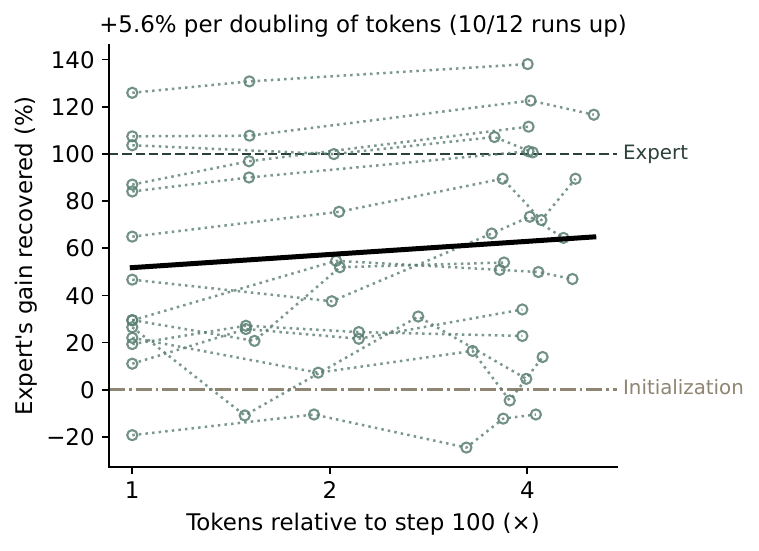}
  \caption{\textbf{\emph{Transfer} does not erode the teacher's other expertise.}
    See \cref{tab:app_token_doubling} for further details.}
  \label{fig:app_other_within_run}
\end{figure*}

\begin{figure*}[t]
  \centering
  \includegraphics[width=0.5\textwidth]{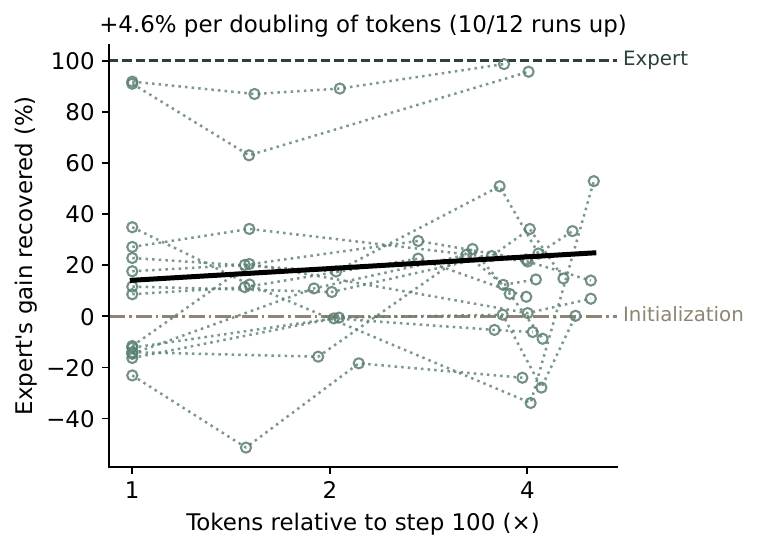}
  \caption{\textbf{Continued distillation does not cause \emph{forgetting}.}
    See \cref{tab:app_token_doubling} for further details.}
  \label{fig:rq5_outside_expertise}
\end{figure*}

\begin{figure}[t]
  \centering
  \includegraphics[width=0.6\textwidth]{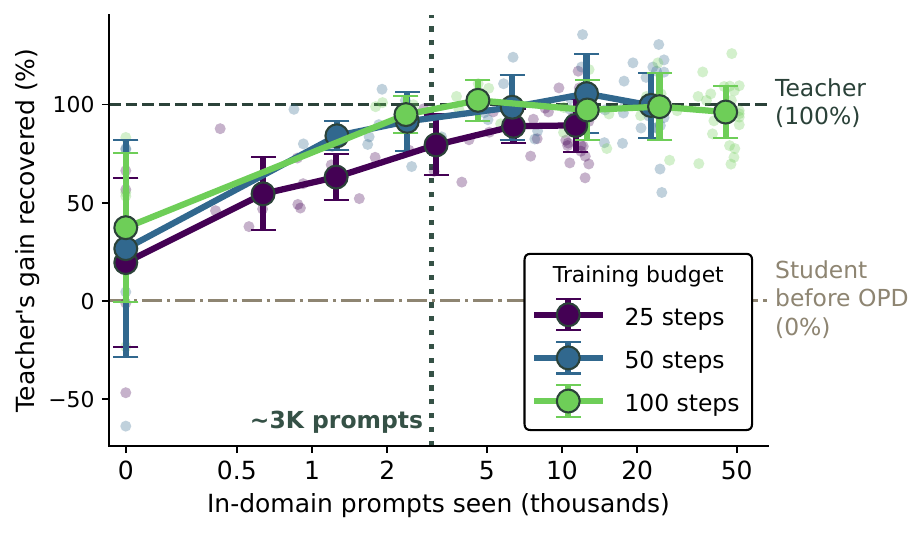}
  \caption{\textbf{\emph{Recovery} against in-domain prompts seen, at each training budget.}
    As in \cref{fig:rq5_prompts} but each line is one training budget (25, 50 or 100 steps). Faint dots are individual checkpoints and the dotted vertical line marks 3K seen prompts. Overall for lower budgets we see an increasing trend in \emph{recovery} as we increase the number of prompts but see plateauing for higher budgets. }
  \label{fig:app_dm_budget}
\end{figure}

\begin{figure}[t]
  \centering
  \includegraphics[width=0.55\textwidth]{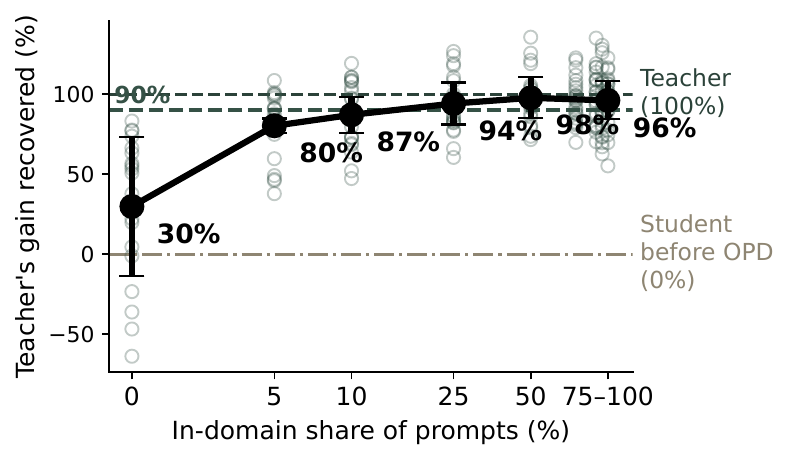}
  \caption{\textbf{Recovery against the in-domain share of prompts.} As \Cref{fig:rq5_prompts}, with the
    in-domain share of prompts on the x-axis. Across domains, even a small share of prompts of about 10-20\% approaches recovery and doesn't decline thereafter.}
  \label{fig:app_dm_share}
\end{figure}

\begin{figure}[t]
  \centering
  \includegraphics[width=0.6\textwidth]{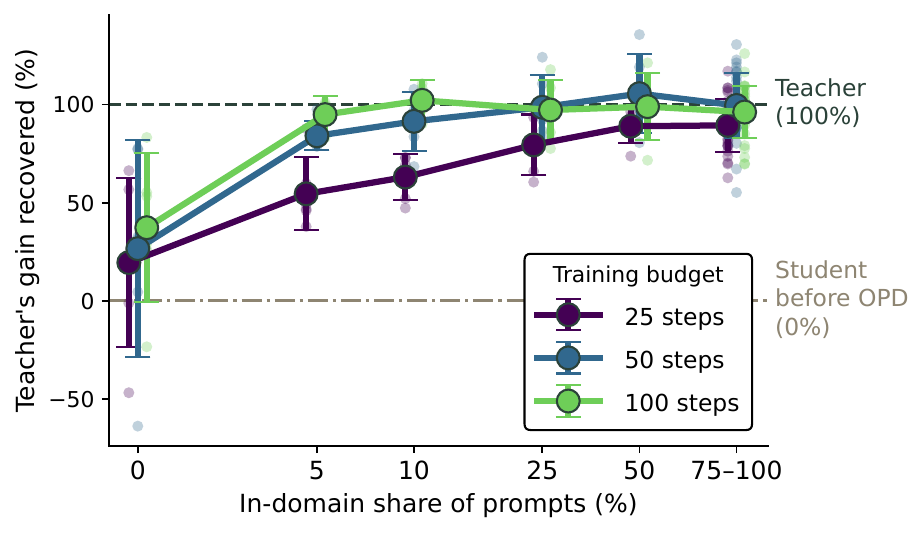}
  \caption{\textbf{\emph{Recovery} against the in-domain share of prompts, at each training budget.} \cref{fig:rq5_prompts} broken down by training budget. With higher compute budget, even a small number of in-domain prompt share is enough for \emph{recovery} whereas for lower training budget, more share of in-domain prompts help.}
  \label{fig:app_dm_share_budget}
\end{figure}

\begin{figure*}[t]
  \centering
  \includegraphics[width=\textwidth]{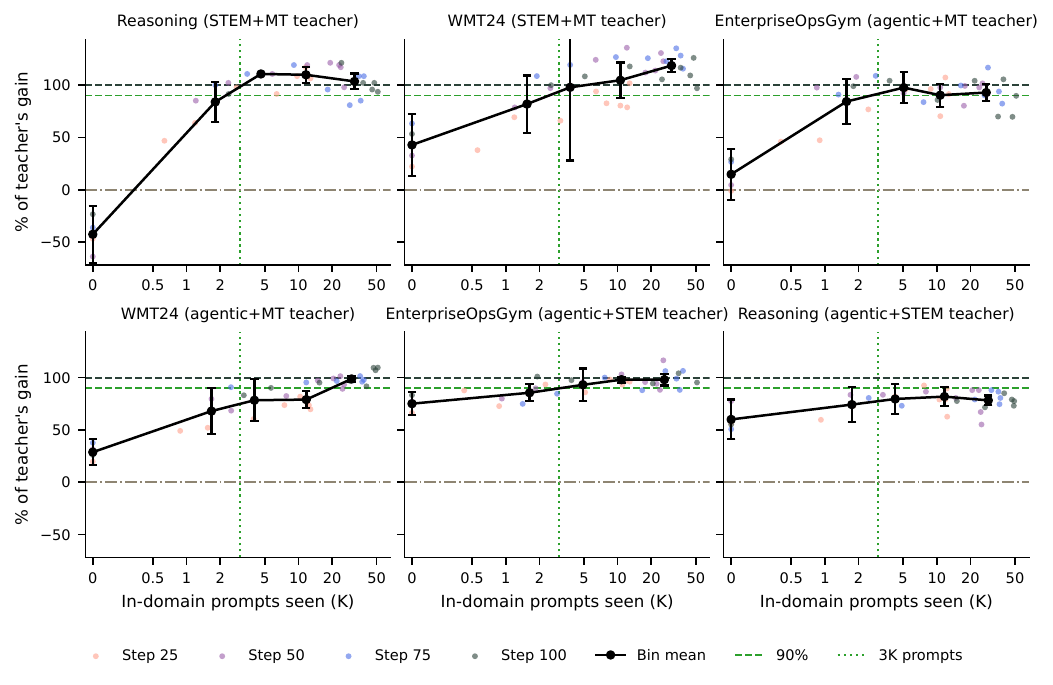}
  \caption{\textbf{Recovery against in-domain prompts seen, by skill/teacher pair.}
    As \Cref{fig:rq5_prompts}, broken down by  skill-teacher pair. Overall, about 3k prompts lead to no significant different between students and the experts across most of the settings. }
  \label{fig:app_dm_prompts}
\end{figure*}

\begin{figure*}[t]
  \centering
  \includegraphics[width=\textwidth]{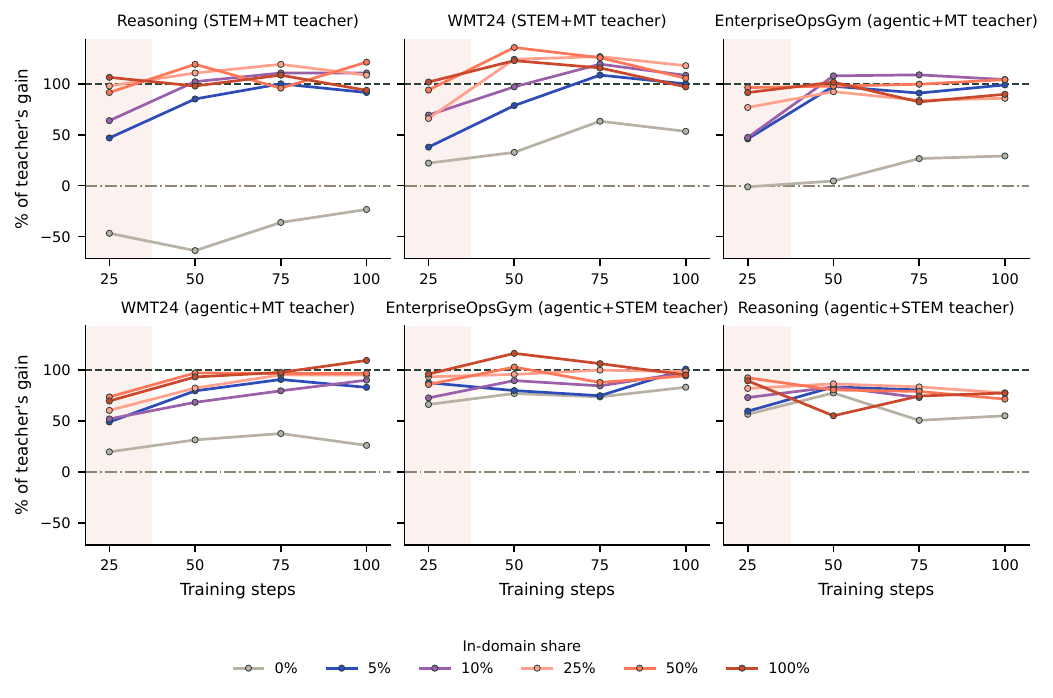}
  \caption{\textbf{Recovery at each training budget by in-domain share, by skill/teacher pair.}
    As \Cref{fig:rq5_steps}, one panel per skill/teacher pair; each line is one data-mix run. The red area
    marks the tight budget of 25 steps.}
  \label{fig:app_dm_steps}
\end{figure*}

\begin{figure}[t]
  \centering
  \includegraphics[width=0.6\textwidth]{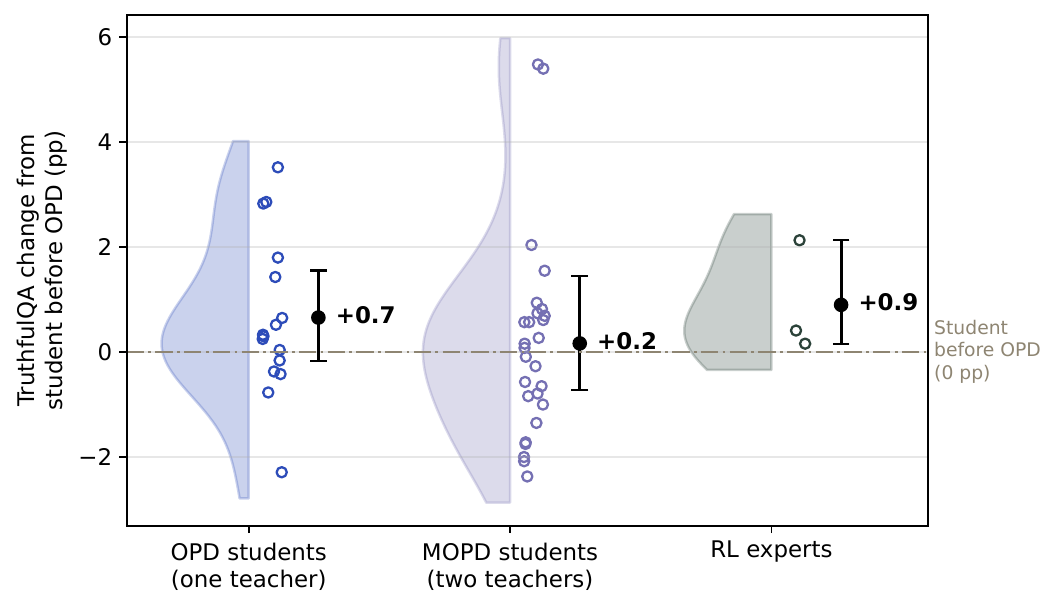}
  \caption{\textbf{TruthfulQA change for OPD students, MOPD students and RL experts as a measure for \emph{forgetting}.} We plot \nmc  students after OPD,
  as well as MOPD as in \cref{sec:rob_mopd} students (steps 25--300, and the RL
    experts (final checkpoints). We find there to be no systematic \emph{forgetting} on TruthfulQA which is a held-out set on which none of the experts were trained on.}
  \label{fig:app_truthfulqa_violin}
\end{figure}

\subsection{Held-out skills and TruthfulQA against in-domain gain}
\begin{figure*}[t]
  \centering
  \includegraphics[width=\textwidth]{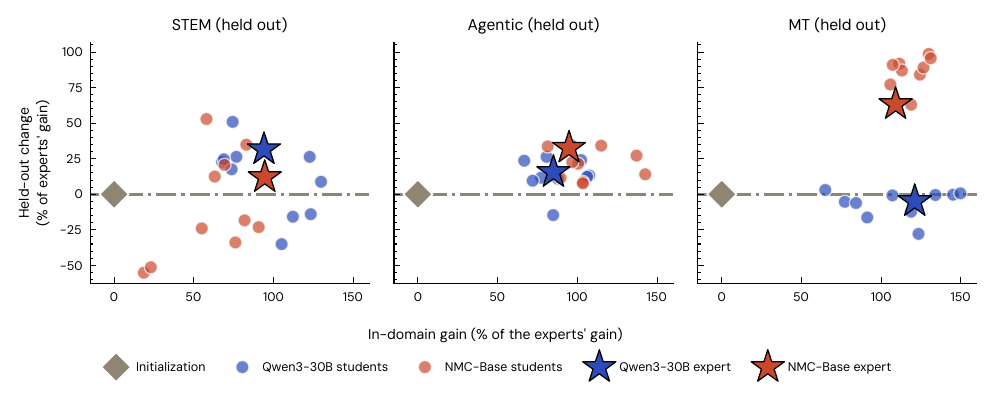}
  \caption{\textbf{Change on the held-out domain against in-domain gain.} RL experts (final checkpoints) and
    students of one RL teacher, \qwen and \nmc, every checkpoint. In every panel the held-out change is only weakly correlated with in-domain gain and the correlation is not
    significant (Spearman $\rho=0.08$, $p=.73$ for STEM as heldout domain; $\rho=0.11$, $p=.63$ for agentic as heldout domain; $\rho=0.26$, $p=.26$ for
    MT as heldout domain)}
  \label{fig:app_heldout_vs_in_domain}
\end{figure*}

\begin{figure*}[t]
  \centering
  \includegraphics[width=0.5\textwidth]{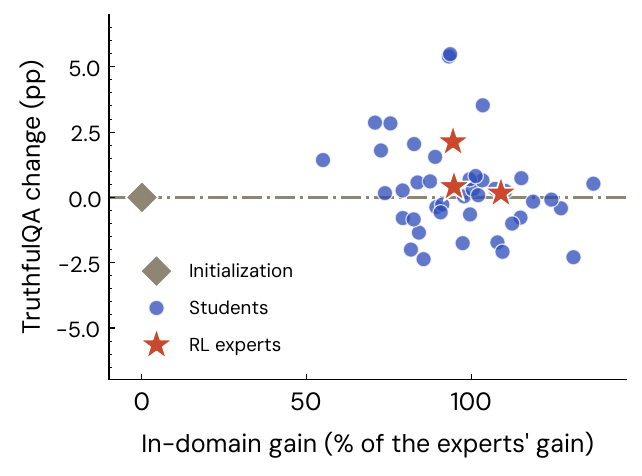}
  \caption{\textbf{TruthfulQA against in-domain gain.} 
    For all the three domains (agentic, STEM and MT) we plot \nmc RL experts, OPD and MOPD students to show low correlation between expertise on any of the 3 domains  with TruthfulQA as we observe Pearson $r=-0.26$, $p=.09$.}
  \label{fig:app_truthfulqa_vs_in_domain}
\end{figure*}

\Cref{fig:app_heldout_vs_in_domain,fig:app_truthfulqa_vs_in_domain} plot each model's change on a skill it was not
trained on, the held-out skill and TruthfulQA, against its in-domain gain. Neither change grows or shrinks with
in-domain gain.

\begin{figure*}[t]
  \centering
  \includegraphics[width=\textwidth]{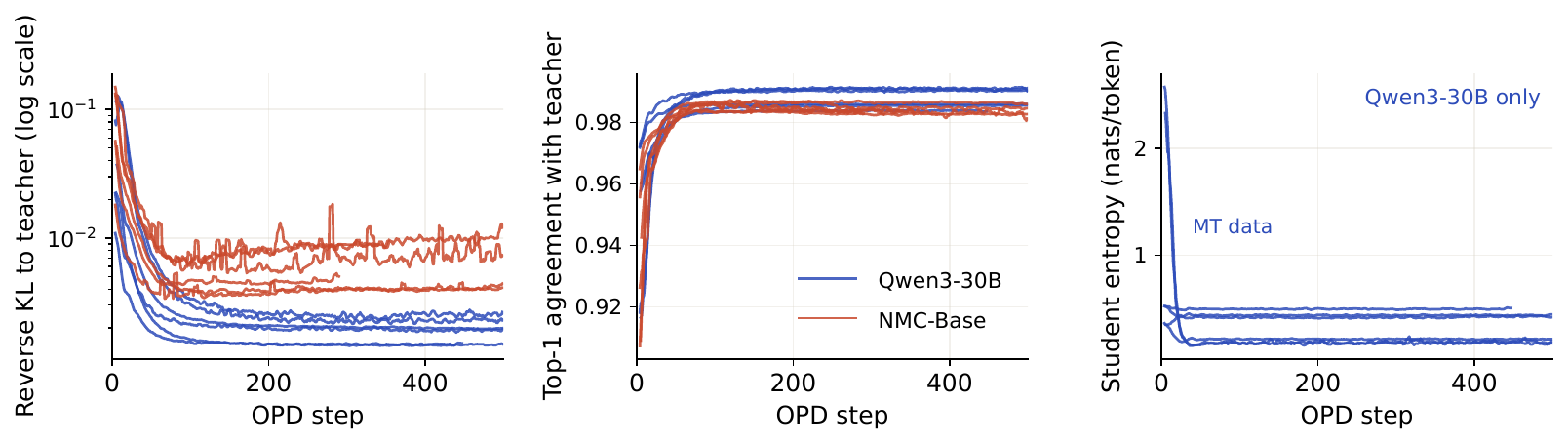}
  \caption{\textbf{OPD training curves.} Reverse KL loss (the training loss, left), top-1 agreement
    with the teacher (middle) and student entropy (right, logged for \qwen only) on the student's own rollouts, for
    the 12 students of RL teachers. All settle within about 50 steps and stay flat thereafter. Note that the two model families use different tokenizers so absolute values are not comparable.}
  \label{fig:training_curve}
\end{figure*}

\subsection{Reinforcement learning with CISPO.}
\label{sec:app_cispo}
We train experts with CISPO \citep{minimax2025minimaxm1scalingtesttimecompute}, an efficient variant of GRPO \citep{shao2024deepseekmathpushinglimitsmathematical}. For a prompt $x$ from a training set $\mathcal{X}$, a sampling
policy $\pi_{\mathrm{old}}$ (a recent copy of the policy $\pi_\theta$ served for generation) produces a group of $G$ responses
$y_1, \dots, y_G$ with rewards $R_i = r(x, y_i)$. Each response $y_i$ gets the group-relative advantage
\begin{equation}
  \hat{A}_{i,t} = \frac{R_i - \mathrm{mean}\big(\{R_j\}_{j=1}^{G}\big)}{\mathrm{std}\big(\{R_j\}_{j=1}^{G}\big)} ,
\end{equation}
and each token $y_{i,t}$ the importance weight between the learner $\pi_\theta$ and the sampler $\pi_{old}$,
\begin{equation}
  \rho_{i,t}(\theta) = \frac{\pi_\theta(y_{i,t} \mid x, y_{i,<t})}{\pi_{\mathrm{old}}(y_{i,t} \mid x, y_{i,<t})} ,
\end{equation}
which is clipped as
\begin{equation}
  \hat{\rho}_{i,t}(\theta) = \mathrm{clip}\big(\rho_{i,t}(\theta),\, 1 - \epsilon^{IS}_{\mathrm{low}},\, 1 + \epsilon^{IS}_{\mathrm{high}}\big) .
\end{equation}
The learner policy $\pi_\theta$ maximises the objective $\mathcal{J}_{\mathrm{CISPO}}$ given by \Cref{eq:cispo} 
\begin{equation}
  \begin{split}
    \mathcal{J}_{\mathrm{CISPO}}(\theta) = {} & \mathbb{E}_{x \sim \mathcal{X},\, \{y_i\}_{i=1}^{G} \sim \pi_{\mathrm{old}}(\cdot \mid x)}
    \Bigg[ \frac{1}{\sum_{i=1}^{G} |y_i|} \sum_{i=1}^{G} \sum_{t=1}^{|y_i|} \\
    & \mathrm{sg}\big(\hat{\rho}_{i,t}(\theta)\big)\, \hat{A}_{i,t} \log \pi_\theta(y_{i,t} \mid x, y_{i,<t}) \Bigg],
  \end{split}
  \label{eq:cispo}
\end{equation}
where $\mathrm{sg}[\cdot]$ is the stop-gradient operator. Unlike in PPO \citep{schulman2017proximalpolicyoptimizationalgorithms}, CISPO clips the importance weight instead of the update, as a result every token contributes to the gradient. Furthermore, CISPO uses no KL penalty towards a reference policy and groups whose responses all receive the same reward that have $\hat{A}_i = 0$, are removed.

\end{document}